\documentclass[a4paper,fleqn]{cas-sc}

\usepackage[authoryear]{natbib}
\usepackage{multirow}%
\usepackage{amsmath,amssymb,amsfonts}%
\usepackage{amsthm}%
\usepackage{mathrsfs}%
\usepackage[title]{appendix}%
\usepackage{xcolor}%
\usepackage{textcomp}%
\usepackage{manyfoot}%
\usepackage{booktabs}%
\usepackage{algorithm}%
\usepackage{algorithmicx}%
\usepackage{algpseudocode}%
\usepackage{listings}%
\usepackage{amssymb}
\usepackage{xcolor}
\usepackage{array}
\usepackage{caption}
\usepackage{amsmath}
\usepackage{graphicx}
\usepackage{pdflscape}
\usepackage{geometry}
\usepackage[strict]{changepage}
\usepackage{subcaption}
\usepackage[export]{adjustbox}
\usepackage{afterpage}
\usepackage{tcolorbox}

\usepackage{xr}
\def\tsc#1{\csdef{#1}{\textsc{\lowercase{#1}}\xspace}}
\tsc{WGM}
\tsc{QE}
\tsc{EP}
\tsc{PMS}
\tsc{BEC}
\tsc{DE}

\begin{document}
\let\WriteBookmarks\relax
\renewcommand{\floatpagefraction}{0.9}
\renewcommand{\textfraction}{0.1}
\renewcommand{\dbltopfraction}{0.95}
\renewcommand{\dblfloatpagefraction}{0.8}
\shorttitle{Shortcut-like Behavior in Foundation Models}    

\shortauthors{Germani et al.}  

\title [mode = title]{When Multi-Institutional Dataset Aggregation Masks Shortcut-like Behavior in Foundation Models for Medical Imaging}  

\author[1]{{Elodie} {Germani}}[orcid=0000-0002-5786-9538]
\credit{Conceptualization, Methodology, Software, Formal analysis, Investigation, Visualization, Writing – original draft.}
\author[2]{{Fatima} {Zeineddine}}
\credit{Resources, Data curation, Clinical guidance, Writing – review \& editing.}
\author[2]{{Charbel} {Mourad}}
\credit{Resources, Data curation, Clinical guidance, Writing – review \& editing}
\author[1]{{Shadi} {Albarqouni}}[orcid=0000-0003-2157-2211]
\cormark[1]
\ead{shadi.albarqouni@ukbonn.de}

\credit{Conceptualization, Supervision, Clinical partnership and data collection protocol, Methodology, Writing – review \& editing, Funding acquisition.}

\affiliation[1]{organization={University of Bonn, University Hospital Bonn, Clinic for Diagnostic and Interventional Radiology},
            city={Bonn},
            country={Germany}}

\affiliation[2]{organization={Lebanese Hospital Geitaoui, Department of Diagnostic Imaging and Interventional Therapeutics}, 
                city={Beirut},
                country={Lebanon}}

\cortext[cor1]{Corresponding author}

\begin{abstract}
Foundation Models are increasingly used in medical imaging, yet their behavior under severe domain heterogeneity remains poorly understood. We study pretrained image encoders as feature extractors for mammography classification across ten datasets spanning diverse acquisition pipelines, populations, and geographic regions. Classifiers trained on aggregated heterogeneous data exhibit dataset-dependent failure modes, with substantial disparities in error rates, confidence, and calibration across datasets. At the representation level, dataset identity is readily recoverable from Foundation Model embeddings, whereas clinical labels are less separable, indicating a low task-to-dataset signal ratio. These findings are consistent with shortcut-like behavior, where dataset-associated structure is more accessible to downstream classifiers than transferable clinical signal. Sequential vector decomposition further shows that much of the linearly recoverable task signal lies in dataset-aligned subspaces, limiting the task information that remains after suppressing dataset-related directions. An exploratory metadata-guided analysis identifies age-associated, label-dependent shifts in predicted probabilities, suggesting cohort-level candidate mediators of dataset-dependent behavior. Dataset-adversarial training, worst-group optimization, and balanced fine-tuning reduce some dataset-level disparities, but robustness gains often come at the expense of aggregate performance. Together, our results show that classifiers trained on Foundation Model features from aggregated datasets can exhibit shortcut-like behavior, highlighting the need for evaluation protocols and representation-learning objectives that explicitly assess and reduce entanglement between spurious and clinical signals.
\end{abstract}

\begin{highlights}
\item Variability in mammography imaging datasets arises at the distribution- and image-level, but also in the features encoded by FMs.
\item Classifiers trained on FM features from aggregated datasets exhibit dataset-dependent failure modes, consistent with vulnerability to dataset-associated shortcuts.
\item Shortcut-like behavior is associated with a low task-to-dataset signal ratio in the embedding space: dataset identity is more readily recoverable than clinical labels, and samples cluster more strongly by dataset than by task label. 
\item Sequential decomposition reveals a strong entanglement between clinical and dataset signals in embeddings, leading to poor performance when removing this subspace from features. 
\item Metadata-guided contrasts reveal age-associated, label-dependent shifts in predicted probabilities, suggesting cohort-level candidate mediators of shortcut-like behavior.
\item Balanced, lightweight fine-tuning can reduce dataset-dependent disparities, but often trades off aggregate performance against robustness. Additional constraints require careful tuning to avoid suppressing clinically useful signals.
\end{highlights}

\begin{keywords}
Foundation Models \sep Medical Imaging \sep Multi-institutional \sep Bias and Generalizability \sep Shortcut-like behavior
\end{keywords}

\maketitle

\section{Introduction}\label{sec:introduction}

Over the past decades, the use of artificial intelligence (AI) in healthcare has grown substantially, with applications ranging from pathology detection and outcome prediction to risk management and the emerging promise of generalist medical AI~\citep{moor_foundation_2023}. Despite these advances, the significant heterogeneity of healthcare data poses major challenges, particularly in multi-institutional studies in which multiple sites contribute data to a central server to train a unified model~\citep{compton_when_2023}. In medical imaging, data heterogeneity can manifest at the patient level, \textit{e.g.}, variations in demographic characteristics~\citep{larrazabal_gender_2020} can influence imaging phenotypes, or at the institutional level, where acquisition protocols~\citep{svanera_fighting_2024} can affect image properties. Disparities in dataset sizes and label distributions across sites introduce additional complexity~\citep{leevy_survey_2018}: disease prevalence may vary geographically, and data collection may serve distinct objectives (\textit{e.g.}, screening vs. diagnostic). 

Collectively, these factors can create substantial discrepancies in model performance across institutions~\citep{ricci_lara_addressing_2022,gichoya2022ai}. These discrepancies can arise from multiple sources, including acquisition protocols, population composition, annotation practices, class prevalence, and potential reliance on dataset-specific spurious correlations~\citep{vasquez-venegas_detecting_2025}. Spurious correlations are misleading heuristics that work for most training examples but do not always hold. In medical imaging, sensitive attributes related to both patient- and acquisition-specific characteristics can be unintentionally encoded in the data. Several studies, including \citep{yi_radiology_2021} on chest X-rays, demonstrate that deep learning models can infer demographic information from medical images. \citep{gichoya2022ai} shows that models could correctly predict a patient’s self-reported ethnicity, even from severely degraded medical images, including cropped, noisy, or corrupted chest X-rays, CT scans, and mammograms. When these sensitive attributes correlate with the clinical outcome, this can lead to biased decision-making due to ``Clever Hans'' effects~\citep{kauffmann_explainable_2025,vasquez-venegas_detecting_2025}, and variable performance across subgroups (\textit{e.g.}, imaging devices~\citep{glocker_machine_2019}, age groups~\citep{chekroud_illusory_2024}, ethnicity~\citep{pierson_algorithmic_2021},  gender~\citep{larrazabal_gender_2020}, and socioeconomic status).

Foundation Models (FMs), usually trained on large, diverse datasets using self-supervised learning, have a strong potential to generalize across diverse data distributions and tasks. These models usually include pretrained image encoders in their architecture to map image data to a latent vector, which is intended to be reusable for downstream tasks (\textit{e.g.}, classification, reconstruction). In multi-institutional studies, working with pre-extracted features from FMs' image encoders rather than raw images can significantly reduce computational costs and storage requirements~\citep{girdhar_imagebind_2023}, as well as confidentiality constraints. Feature-based and zero-shot approaches also facilitate the development of models with smaller labeled datasets, a crucial advantage when high-quality annotations are scarce. 

However, recent studies show that FMs are not exempt from biases~\citep{khan_how_2023,glocker_risk_2023}, including in medical imaging~\citep{jin2024fairmedfm} at varying degrees and across various dataset characteristics. In~\citep{glocker_risk_2023}, task-specific FMs are found to encode sex- and race-related information from chest X-rays and exhibit clinically relevant subgroup performance disparities, raising concerns about their safety in deployment. \citep{yang_demographic_2025} report that zero-shot systems in medical vision-language models could underdiagnose marginalized and intersectional subgroups across multiple chest X-ray datasets, while their latent representations retain substantial demographic information. Nevertheless, sensitive attributes are often incomplete or unavailable in publicly available datasets, limiting any causal experiment. In addition, it is still unclear to what extent pretrained image representations used as frozen features encode site- or patient-specific shortcuts.

In previous works~\citep{germani2025bias}, we investigated the cross-dataset generalizability of FMs, with an emphasis on robustness to dataset shift and fairness in multi-institutional breast mammography classification settings. We curated 10 mammography datasets, including data from underrepresented regions and an in-house dataset, and built balanced subsamples from each. Using frozen FM backbones (task-specific, domain-specific, and cross-domain variants), we showed that linear classifiers trained on features extracted from any single dataset fail to generalize reliably to unseen datasets. Aggregating datasets improved overall performance, yet significant disparities remained across underrepresented subgroups, such as extreme breast densities and age groups, suggesting reliance on spurious features prevalent in the aggregated data that boosted aggregated metrics while failing to learn subgroup-invariant features. Post-hoc fairness and domain-adaptation methods yielded only limited gains, suggesting a strong influence of spurious dataset-related features on FM embeddings. 

Here, we extend this work to characterize, evaluate, and understand the organization of FMs' embeddings under dataset shifts, commonly encountered in multi-institutional settings. We hypothesize that significant variability across datasets can induce spurious correlations, particularly when features extracted by FMs exhibit high information about dataset-specific attributes and low information about clinically relevant attributes. Downstream classifiers may exploit these correlations, leading to poor generalization and reliability. Throughout this work, we use the term ``shortcut-like behavior'' to refer to settings in which dataset identity is readily recoverable from the input data and classifiers exhibit dataset-dependent decision behavior suggestive of reliance on dataset-associated structure, including acquisition-, preprocessing-, or cohort-related factors.

Our contributions are the following: using the same set of ten mammography datasets, without any sample or class balancing, as a heterogeneous and representative use case of dataset shift in multi-institutional settings, \textbf{(i)} we extensively characterize cross-dataset variability at the distribution-, image-, and feature-level, presenting an overview of potential sources of spurious correlations in a real-world scenario with significant imbalance across datasets and \textbf{(ii)} we show that classifiers trained on FM features from aggregated datasets exhibit dataset-dependent failure modes, and provide evidence that these failures are consistent with reliance on dataset-associated, non-transferable features. Compared with our previous study, which primarily evaluated cross-dataset generalization and subgroup disparities, the present work shifts the focus from performance evaluation to representation-level diagnosis. Specifically, \textbf{(iii)} we introduce complementary probes of shortcut risk at the representation level through dataset recoverability, task vs. dataset separability, and a proxy for mutual information with task and dataset. We apply this evaluation protocol to two clinically relevant tasks: breast density and breast lesion classification, enabling us to measure performance and assess prediction robustness across datasets. \textbf{(iv)} Finally, we combine geometric decomposition, metadata-guided exploratory analysis, and mitigation experiments, beyond the post hoc strategies explored in~\citep{germani2025bias}, to investigate how dataset-specific nuisance signals and task-related information are entangled in FMs' feature space. 

\section{Material and Methods}

We study the use of pretrained Foundation Models as image feature extractors for multi-institutional mammography classification under heterogeneous acquisition conditions and geographically diverse cohorts. We consider two clinically relevant tasks:
(i) breast lesion classification into \{\textit{Healthy}, \textit{Benign}, \textit{Malignant}\}, and
(ii) breast density classification into BI-RADS density classes \{A,B,C,D\}.
Because not all datasets provide both label types, each task is trained and evaluated on the subset of images for which the corresponding ground-truth labels are available, with multi-dataset aggregation (models trained on pooled datasets and evaluated per dataset to quantify shortcut-like behavior).

\begin{figure}[t]
    \centering
    \includegraphics[width=\linewidth]{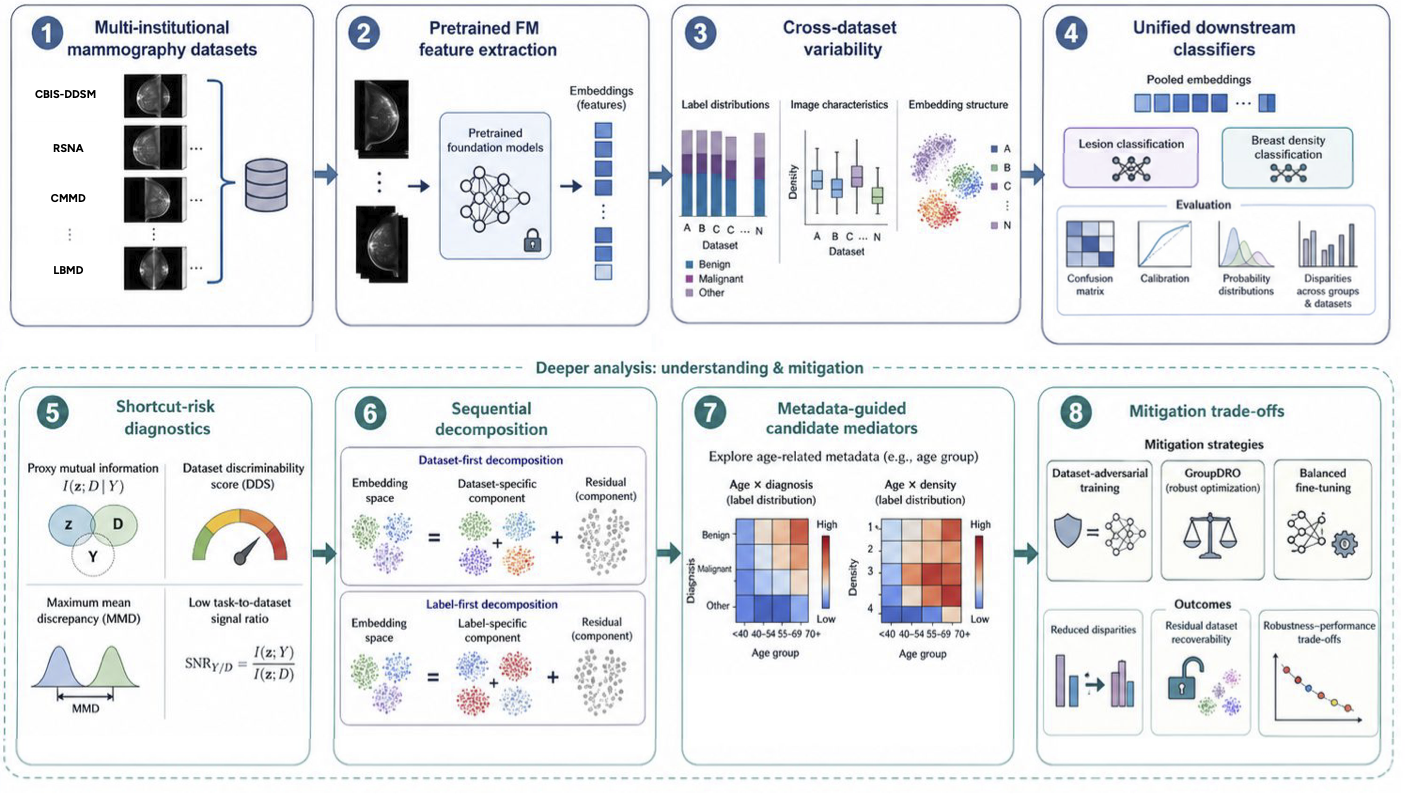}
    \caption{\textbf{Overview of the analysis.} (1) Multi-institutional mammography datasets are curated from heterogeneous institutions, populations, and acquisition pipelines, harmonized, and (2) processed with pretrained Foundation Model (FM) image encoders to obtain feature embeddings. (3) We characterize cross-dataset variability at the label-distribution, image-characteristic, and embedding-structure levels. (4) Unified downstream classifiers are then trained on pooled FM embeddings for breast lesion and breast density classification and evaluated using both pooled and dataset-stratified metrics, including confusion matrices, calibration, predicted-probability distributions, and dataset-level disparities. (5) To assess shortcut risk in the embedding space, we quantify dataset and task signals using proxy mutual information, Dataset Discriminability Score (DDS), and Maximum Mean Discrepancy (MMD). (6) We then perform sequential decomposition to examine whether task- and dataset-aligned signals occupy separable or entangled subspaces. (7) An exploratory metadata-guided analysis evaluates whether clinical or demographic variables, such as age, induce label-dependent shifts in predicted probabilities and may act as candidate mediators of dataset-dependent behavior. (8) Finally, mitigation strategies, including dataset-adversarial training, GroupDRO, and fine-tuning, are evaluated to assess trade-offs between reducing disparities, dataset recoverability, and preserving performance.}
    \label{fig:workflow}
\end{figure}

\subsection{Multi-institutional mammography datasets}\label{sec:method:preproc}
We gather 10 mammography datasets from diverse countries and institutions to ensure a heterogeneous and realistic analysis. Our collection includes four prominent datasets: the Digital Database for Screening Mammography \textbf{(CBIS-DDSM)}~\citep{cbisddsm} from the USA, the RSNA Screening Mammography Breast Cancer Detection Dataset \textbf{(RSNA)}~\citep{rsna} from the USA and Australia, \textbf{INbreast}~\citep{moreira_inbreast_2012} from Portugal, and Mammographic Image Analysis Society \textbf{(MIAS)}~\citep{suckling_mammographic_2015} from the UK. To further capture diversity and address the under-representation of certain regions, we integrate datasets including the Chinese Mammography Database \textbf{(CMMD)}~\citep{cai_online_2023}, \textbf{VinDr-Mammo}~\citep{nguyen_vindr-mammo_2023} from Vietnam, the Categorized Digital Database for Low Energy and Subtracted Contrast Enhanced Spectral Mammography images \textbf{(CDD-CESM)}~\citep{khaled_categorized_2022} from Egypt, the King Abdulaziz University Breast Cancer Mammogram Dataset \textbf{(KAU-BCMD)}~\citep{alsolami_king_2021} from Saudi Arabia, and the Mammogram Mastery dataset \textbf{(MMD)}~\citep{aqdar_mammogram_2024} from Iraq. Additionally, we incorporate the Lebanese Breast Mammography Dataset \textbf{(LBMD)}, an in-house dataset assembled exclusively for this research project through a clinical partnership. All cases are biopsy-confirmed, and the data collection protocol received full ethical approval. The dataset was co-developed with clinical collaborators at the Lebanese Hospital Geitaoui, Beirut, Lebanon. To our knowledge, \textbf{LBMD} is one of the few mammography datasets in the Levant region that addresses a significant geographic gap in the existing literature. 

Details about the composition and properties of the datasets are available in Table~\ref{fig:dataset-diversity}. Each dataset contributes one or both label types (lesion and/or density), with label availability and class distributions varying substantially across datasets. We remove (i) samples lacking the required label, and (ii) corrupted files or unreadable pixel arrays. To enable unified evaluation, we harmonize dataset-specific label taxonomies into the common label spaces above. For breast lesion classification, datasets providing binary labels (in particular, MMD) (\textit{e.g.}, cancer vs. non-cancer) are mapped into the closest subset of \{\textit{Healthy}, \textit{Malignant}\}. For density classification, annotations are mapped to BI-RADS A-D. If provided in alternative scoring systems, we follow the official conversion~\citep{d2003breast}. 

For each dataset, we construct non-overlapping splits with a 70/30 split. We enforce patient-level splitting (no patient overlap across sets) to prevent data leakage. For unified training, we aggregate the training splits of all contributing datasets and keep the test sets dataset-specific to evaluate generalization and fairness per dataset. 

All mammography images are converted to a consistent intensity representation and spatial format before feature extraction. We apply the pre-processing protocol proposed in~\citep{ghosh_mammo-clip_2024} to mitigate dataset-specific artifacts: (i) convert DICOMs to raw pixel arrays when needed, preserving the native bit depth; (ii) normalize intensities per image in the range 0-255 using min-max scaling; (iii) remove constant-value or near-zero borders via thresholding and connected-component masking, treating pixel intensities in the 0-9 range as background when applicable (as in Figure~\ref{fig:dataset-diversity}B); (iv) crop to the breast region using the most significant connected component; (v) resize while preserving aspect ratio, then pad to a standard canvas; (vi) equalize the intensity histogram of the image for contrast enhancement. The final images have a typical aspect ratio of 1:1.6-2 and are resized to $1520\times 912$ pixels. All pre-processing is applied identically across datasets to avoid dataset-dependent transformations.

\subsection{Foundation Models}
We consider several Foundation Models drawn from recent reviews~\citep{paschali_foundation_2025,moor_foundation_2023} that differ in their characteristics. \textbf{MammoCLIP}~\citep{ghosh_mammo-clip_2024} (modality-specific FM) was trained on 25,355 mammograms from the UPMC dataset using contrastive multi-view learning and yields 2,048-dimensional features via its EN-B5 encoder. We also used two medical FM: \textbf{PubMedCLIP}~\citep{eslami_pubmedclip_2023} and \textbf{GLORIA}~\citep{Huang_2021_ICCV}. GLORIA was developed on 200,000 X-ray images and employs a ResNet-50 backbone to produce 512-dimensional embeddings. PubMedCLIP is a fine-tuned version of the \textbf{CLIP}~\citep{radford_learning_2021} FM for the medical domain based on PubMed articles. It was trained on 81,825 radiology images with several medical imaging modalities and their corresponding captions, employs a ResNet-50 backbone, and outputs 512-dimensional embeddings. Additionally, we investigate two Vision Foundation Models: \textbf{CLIP}~\citep{radford_learning_2021} was trained on 400 million internet-sourced image-text pairs with contrastive learning, while \textbf{DINOv2}~\citep{oquab_dinov2_2023} uses a self-distillation framework on 142 million images to generate lightweight representations of size 384. 

For each FM, we use the publicly released weights and, in addition to our general preprocessing, apply the recommended image tokenization pipeline from the corresponding authors, whenever available. Models are used in inference mode for frozen-feature experiments.

\subsection{Unified downstream classifiers}
Let $\mathcal{X}$ denote the space of pre-processed mammography images, $\mathcal{Y}$ the label space for a given task, and $\mathcal{D}$ the set of datasets. A labeled sample is $(x_i,y_i,d_i)$ with $x_i\in\mathcal{X}$, $y_i\in\mathcal{Y}$, and $d_i\in\mathcal{D}$, and the dataset is
$\mathcal{S}=\{(x_i,y_i,d_i)\}_{i=1}^N$.

Given an FM feature extractor $\phi:\mathcal{X}\to\mathbb{R}^m$, we compute an embedding \(z_i=\phi(x_i)\in\mathbb{R}^m,\) where $m$ is model-specific.
For transformer-based backbones, $z_i$ corresponds to the pooled representation. For CNN-based backbones, $z_i$ is the output feature vector of the final fully connected layer. To reduce scale effects, we apply feature normalization \(\tilde{z}_i = \frac{z_i - \mu}{\sigma},\) where $(\mu,\sigma)$ are computed on the training set embeddings. 

We train downstream classifiers on top of FM embeddings for each task. Let $g_\theta$ denote the classifier head. We use a linear classifier with one-vs-rest softmax activation \(p_\theta(y=k\mid x)=\mathrm{softmax}_k(W \tilde{z} + b)\). In the frozen setting, $\phi$ is fixed and only the linear head parameters $\theta=\{W,b\}$ are optimized.
We minimize the weighted cross-entropy (WCE) to handle class imbalance:
\(   \mathcal{L}_{\mathrm{WCE}}(\theta;\mathcal{S})
= \frac{1}{N}\sum_{i=1}^N w_{y_i}\, \ell\!\left(y_i, g_\theta(\tilde{z}_i)\right) \)

where $\ell$ is the cross-entropy loss and $w_{y}$ is the inverse-frequency class weight computed on the training split:
$w_{y}\propto 1/\mathrm{freq}(y)$, normalized such that $\sum_y w_y=|\mathcal{Y}|$.

To evaluate the impact of pooling heterogeneous datasets, we train unified classifiers on the union of all training splits:
\(\mathcal{S}_{\mathrm{union}}=\bigcup_{d\in\mathcal{D}} \mathcal{S}^{(d)}_{\mathrm{train}}.\) with the Adam optimizer using a learning rate of $1e-3$ and a weight decay of $1e-4$. Hyperparameters (batch size $B$ and number of epochs $E$) are tuned using 5-fold cross-validation (CV) and a grid search over $B = 32, 64, 128$ and $ E = 0$ to 100 epochs. We compute validation loss every 10 epochs and select the best checkpoint accordingly. Performance metrics (F1-score, AOD, EOD, etc.) are computed on the test set with each CV model and averaged across models. 

\subsection{Evaluation metrics}

\paragraph{\textbf{Predictive performance}}
We report weighted F1-score as the primary metric due to class imbalance:
\(\mathrm{F1}_{\mathrm{weighted}} = \sum_{k\in\mathcal{Y}} \pi_k\, \mathrm{F1}_k,\) where $\pi_k$ is the class prevalence in the evaluation set.
We additionally include confusion matrices for per-class error analysis.

\paragraph{\textbf{Fairness across datasets}}
To quantify disparities across datasets, we compute group fairness metrics per dataset $d$ relative to the pooled remainder $\neg d$. For each class $k$, define:
\(
\mathrm{TPR}_{d,k} = P(\hat{y}=k \mid y=k, d), \quad
\mathrm{FPR}_{d,k} = P(\hat{y}=k \mid y\neq k, d).
\)
We then compute {Equal Opportunity Difference (EOD)} and {Average Odds Difference (AOD)}:
\begin{equation}
\mathrm{EOD}_{d,k} = \mathrm{TPR}_{d,k} - \mathrm{TPR}_{\neg d,k}, \quad \quad \quad 
\mathrm{AOD}_{d,k} = \frac{1}{2}\Big[(\mathrm{TPR}_{d,k}-\mathrm{TPR}_{\neg d,k}) + (\mathrm{FPR}_{d,k}-\mathrm{FPR}_{\neg d,k})\Big]
\end{equation}
Values closer to 0 indicate reduced disparity.

\paragraph{\textbf{Calibration}}
We assess calibration using classwise reliability diagrams, Expected Calibration Error (ECE), and Maximum Calibration Error (MCE). We bin predicted confidences into $M=10$ bins and compute:
\begin{equation}
\mathrm{ECE} = \sum_{m=1}^M \frac{|B_m|}{N}\left|\mathrm{acc}(B_m) - \mathrm{conf}(B_m)\right|
\end{equation}

\subsection{Shortcut risk diagnostics}
\paragraph{\textbf{Dataset Discriminability Score (DDS)}}
To quantify how strongly dataset identity is encoded in the representation space, we compute a \emph{Dataset Discriminability Score (DDS)} from frozen embeddings. Given images $x_i$, a fixed feature extractor $\phi(\cdot)$, embeddings $z_i=\phi(x_i)\in\mathbb{R}^p$, and dataset labels $d_i\in\{1,\dots,|D|\}$, we train a multinomial logistic regression probe to predict $d_i$ from $z_i$ by minimizing the cross-entropy loss:
\begin{equation}
\min_{W,b}\; -\frac{1}{N}\sum_{i=1}^N \log \left( \mathrm{softmax}(W z_i + b)_{d_i} \right).
\end{equation}
We evaluate the probe using stratified $K$-fold cross-validation (with stratification over $d_i$) and report the {macro-F1} averaged across folds (mean $\pm$ s.d.) as DDS. Higher DDS indicates that the dataset identity is more linearly recoverable (a stronger dataset signature) in the embedding space, whereas lower DDS indicates reduced dataset identifiability.

\paragraph{\textbf{Maximum Mean Discrepancy (MMD) between groups}}
To measure distributional separation in embedding space, we compute the Maximum Mean Discrepancy (MMD) between empirical embedding distributions for (i) {datasets} (dataset separability) and (ii) {classes} (task separability). Let $\{z_i\}_{i=1}^{n}\sim P$ and $\{z'_j\}_{j=1}^{m}\sim Q$ denote embeddings drawn from two groups. For a positive-definite kernel $k(\cdot,\cdot)$, the squared MMD is
\begin{equation}
\mathrm{MMD}^2(P,Q)=
\mathbb{E}_{z,z'\sim P}[k(z,z')]
+\mathbb{E}_{\tilde z,\tilde z'\sim Q}[k(\tilde z,\tilde z')]
-2\,\mathbb{E}_{z\sim P,\tilde z\sim Q}[k(z,\tilde z)].
\end{equation}
We estimate $\mathrm{MMD}^2$ from finite samples using the (unbiased) empirical estimator:
\begin{equation}
\widehat{\mathrm{MMD}}^2=
\frac{1}{n(n-1)}\sum_{i\neq i'} k(z_i,z_{i'})
+\frac{1}{m(m-1)}\sum_{j\neq j'} k(z'_j,z'_{j'})
-\frac{2}{nm}\sum_{i=1}^{n}\sum_{j=1}^{m} k(z_i,z'_j).
\end{equation}
To avoid conflating MMD with unequal group sizes, we use {balanced subsampling} when $n\neq m$: for each pair of groups we subsample to $\min(n,m)$ embeddings from each group (without replacement) and average $\widehat{\mathrm{MMD}}^2$ over repeated subsamples. For {cross-dataset MMD}, we compute pairwise MMD for all dataset pairs and report the mean over pairs (lower values indicate reduced dataset separation). For {cross-class MMD}, we compute pairwise MMD for all class pairs and report the mean over pairs (higher values indicate stronger class separability).

\paragraph{\textbf{Mutual-information proxy for dataset identifiability}}
To complement DDS, we quantify how informative individual embedding dimensions are about dataset identity via a
mutual-information (MI) \emph{proxy}. Let $z_i=\phi(x_i)\in\mathbb{R}^p$ denote the frozen embedding of image $x_i$
and let $d_i\in\{1,\dots,|D|\}$ be its dataset label. For each embedding coordinate $k\in\{1,\dots,p\}$, we estimate
$I(z^{(k)}; d)$ by discretizing the scalar values $\{z_i^{(k)}\}$ into $B=10$ equal-frequency bins (quantile binning)
computed on the pooled samples, forming a discrete variable $\tilde z^{(k)}\in\{1,\dots,B\}$. We then compute
\begin{equation}
\widehat{I}(\tilde z^{(k)}; d)=\sum_{b=1}^{B}\sum_{r=1}^{|D|} \hat p(b,r)\,\log \frac{\hat p(b,r)}{\hat p(b)\hat p(r)},
\end{equation}
where $\hat p(\cdot)$ denotes empirical frequencies.
To mitigate class imbalance across datasets, we compute $\widehat{I}$ on a balanced subset of $N=100$ samples per dataset-class (randomly subsampled with replacement).
Finally, we summarize dataset-identifiability in the embedding by ranking dimensions by $\widehat{I}(\tilde z^{(k)}; d)$
and reporting the {Top-50 MI proxy}, defined as the average MI across the 50 highest-scoring dimensions:
\(
\mathrm{MI\text{-}Top50}=\frac{1}{50}\sum_{k\in \mathcal{K}_{50}} \widehat{I}(\tilde z^{(k)}; d),
\)
where $\mathcal{K}_{50}$ indexes the 50 dimensions with the largest estimated MI.

\subsection{Sequential decomposition of label- and dataset-aligned signal}

The goal of the decomposition is to investigate how the linearly predictive components of dataset identity and task labels are organized in the embedding space, in a way that is both stable and directly comparable to the other representation-level diagnostics used in this study. Understanding this organization could, for instance, guide the choice of mitigation strategy under dataset shift: if the embedding contains very few task-related signals after removing dataset-related components, we can reasonably expect that strong adversarial constraints could mitigate dataset-dependent behavior, but the remaining signal would not be sufficient for achieving good classification performance. We therefore propose to analyze the latent structure of this information by sequentially decomposing dataset- and label-aligned subspaces, learning linear mapping using ridge regression on the training sets to predict the dataset component for each class. The span of the predicted component defines a dataset-only subspace, on which we apply a second regression from label identity to define a label-after-dataset subspace. As the decomposition is order-dependent, we also consider the reverse order to obtain label-only and dataset-after-label subspaces.

Ridge regression is chosen for three reasons. First, it yields a well-defined orthogonal projection, making the resulting subspace deterministic and reproducible. Second, it is robust to overfitting in the high-dimensional regime. Third, its linearity ensures that the decomposed components are directly interpretable with respect to the DDS and proxy MI metrics and that any residual task signal estimated after subspace removal is not an artifact of nonlinear approximation. Non-linear alternatives such as independent component analysis or adversarial autoencoders would yield more expressive decompositions but would break this comparability, conflating representation geometry with probe capacity. We therefore treat the ridge-based decomposition as a conservative, lower-bound estimate of label-dataset entanglement under linear separability assumptions, consistent with this evaluation framework.

Let $z_i = \phi(x_i) \in \mathbb{R}^p$ denote the frozen embedding of sample $x_i$, with task label $y_i \in \{1,\dots,K\}$ and dataset identity $d_i \in \{1,\dots,M\}$. As in the main linear probe experiments, all embeddings are standardized using the mean and standard deviation estimated on the training set, and all subspaces are learned on the training set and transferred out-of-sample to the test set. 
\paragraph{\textbf{Dataset-first decomposition.}} We first estimate a \emph{dataset-first} component by learning, within each class $k$, a linear mapping from dataset one-hot encodings to embeddings:
\begin{equation}
W_k = \arg\min_W \sum_{i:y_i=k} \| z_i - D_i W \|_2^2 + \lambda \|W\|_2^2,
\end{equation}
where $D_i \in \{0,1\}^M$ is the one-hot encoding of dataset identity. The predicted prototypes $D_i W_k$ are collected across classes, and their span defines a dataset-only subspace $\mathcal{S}_{D|Y}$. For both train and test embeddings, we then compute the orthogonal projection
\(
z_i^{D\text{-only}} = P_{\mathcal{S}_{D|Y}}(z_i)\,,\,
r_i^{(1)} = z_i - z_i^{D\text{-only}}.
\)
Next, on the residuals $r_i^{(1)}$, we fit a global ridge regression from label identity to define a residual label-aligned subspace $\mathcal{S}_{Y| \neg D}$ and compute,
\begin{equation}
z_i^{Y\text{-after-}D} = P_{\mathcal{S}_{Y| \neg D}}(\tilde r_i^{(1)}),
\qquad
\tilde r_i^{(2)} = \tilde r_i^{(1)} - z_i^{Y\text{-after-}D}.
\end{equation}

\paragraph{\textbf{Label-first decomposition.}}
Because the decomposition is order-dependent, we also consider the reverse order. We first learn a label-aligned subspace by fitting ridge regression from task labels to the full embeddings:
\begin{equation}
W_Y^{(0)} = \arg\min_W \sum_i \| z_i - Y_i W \|_2^2 + \lambda \|W\|_2^2,
\end{equation}
which defines $\mathcal{S}_{Y}^{(0)}$ and the projection
\(
z_i^{Y\text{-only}} = P_{\mathcal{S}_{Y}^{(0)}}(z_i),
\,,\,
\tilde r_i^{(1)} = z_i - z_i^{Y\text{-only}}.
\)
On the residuals $\tilde r_i^{(1)}$, we then fit a global ridge regression from dataset identity to define a residual dataset-aligned subspace $\mathcal{S}_{D| \neg Y}$ and compute
\begin{equation}
z_i^{D\text{-after-}Y} = P_{\mathcal{S}_{D| \neg Y}}(\tilde r_i^{(1)}),
\qquad
\tilde r_i^{(2)} = \tilde r_i^{(1)} - z_i^{D\text{-after-}Y}.
\end{equation}
This ordering provides a sensitivity analysis of how much task-relevant information is lost when dataset-aligned directions are removed first, versus how much dataset information remains after label-aligned directions are removed.

\paragraph{\textbf{Evaluation of decomposed components.}}
Each component is evaluated independently using the same type of multinomial logistic regression probes as in the main DDS analysis. For every component, we train (i) a task probe to predict the clinical target and report weighted and macro F1-scores, and (ii) a dataset probe to predict dataset identity and report macro-F1. To quantify how much of the embedding norm is captured by each component, we further compute the relative Frobenius energy
\(
E(Z_c) = \frac{\|Z_c\|_F^2}{\|Z\|_F^2},
\)
where $Z_c$ denotes the matrix of component embeddings over a split and $Z$ the corresponding full-embedding matrix. We interpret the dataset-first decomposition as a conservative estimate of label-invariant signal, and the label-first decomposition as an upper bound on label-aligned signal before dataset removal. A large gap between these two views indicates strong entanglement between task-relevant and dataset-related structure in the representation.

\subsection{Metadata-guided analysis of candidate shortcut mediators}

To explore observable factors that may contribute to dataset-dependent prediction behavior, we perform an exploratory metadata-guided analysis. The goal of this analysis is not to establish causal effects, but to identify candidate clinical or demographic mediators whose association with model outputs could be consistent with shortcut-like behavior. We focus on metadata that may be correlated with the target label and unevenly distributed across datasets, such as age groups.

For each downstream task and each predicted class \(k\), we use the predicted probability \(\hat{p}_{i,k}\) of sample \(i\) as the dependent variable. We fit a dataset-adjusted linear model of the form:
\begin{equation}
\hat{p}_{i,k}
=
\alpha_k
+
\delta_{k,d_i}
+
\beta_{k,y_i}
+
\theta_{k,m_i}
+
\phi_{k,y_i,m_i}
+
\epsilon_{i,k},
\end{equation}
where \(d_i\) denotes the dataset identity, \(y_i\) the true task label, and \(m_i\) the metadata value. The term \(\delta_{k,d_i}\) adjusts for dataset-specific baseline differences, while \(\phi_{k,y_i,m_i}\) captures label-by-metadata interactions. These interactions are included to test whether a metadata value shifts predicted probabilities in different ways depending on the true label. Samples with missing metadata values are excluded from the corresponding analysis. For each fitted model, we use heteroscedasticity-robust standard errors.

To make the effects directly interpretable, we compute one-vs-rest metadata contrasts. For a metadata value \(m\), true label \(y\), and predicted class \(k\), we estimate:
\begin{equation}
\Delta_k(y,m)
=
\mathbb{E}\left[\hat{p}_k \mid y,m\right]
-
\frac{1}{|\mathcal{M}|-1}
\sum_{m' \neq m}
\mathbb{E}\left[\hat{p}_k \mid y,m'\right],
\end{equation}
where \(\mathcal{M}\) is the set of possible metadata values. Expectations are computed from the fitted model, conditioned on the true label and marginalized over the empirical dataset distribution. Thus, \(\Delta_k(y,m)\) measures how much a metadata value increases or decreases the probability of being classified as class \(k\), compared with the average of all other metadata values, after adjustment for dataset identity.

Contrasts are reported in percentage points \(\Delta^{(\mathrm{pp})}_k(y,m) = 100 \times \Delta_k(y,m)\). Positive values indicate that the metadata value increases the predicted probability of class \(k\), whereas negative values decrease it. We correct the resulting \(p\)-values across the tested contrasts using the false discovery rate procedure. We interpret these contrasts as hypothesis-generating evidence for candidate shortcut mediators. In particular, a positive off-diagonal contrast, in which a metadata value increases the probability of a predicted class that differs from the true label, is considered suggestive of a metadata-associated shift in the model's decision rule. Because metadata may be correlated with both clinical phenotype and dataset identity, these analyses should not be interpreted as causal identification of the underlying shortcut cues.

\subsection{Bias mitigation strategies}
We evaluate mitigation strategies designed to reduce reliance on dataset-specific artifacts while preserving clinically relevant signal.

\paragraph{\textbf{Group distributionally robust optimization (GroupDRO)}}
We implement GroupDRO to optimize performance on the worst-performing groups. We define groups as \(g(x_i,y_i,d_i)\in\mathcal{G},\) with $\mathcal{G}$ chosen as datasets ($\mathcal{G}=\mathcal{D}$) pairs (\textit{i.e.}, groups correspond to datasets). GroupDRO minimizes the maximum group risk:
\begin{equation}
\min_{\theta}\;\max_{q\in\Delta}\;\sum_{g\in\mathcal{G}} q_g\, \mathcal{L}_g(\theta),
\end{equation}
where $\Delta$ is the probability simplex and $\mathcal{L}_g$ is the empirical loss restricted to group $g$.

\paragraph{\textbf{Domain-adversarial training (DANN)}}
To encourage domain-invariant features, we implement a DANN objective with a dataset classifier $h_\psi$ and a gradient reversal layer (GRL). The training objective is:
\begin{equation}
\min_{\phi,\theta}\;\max_{\psi}\;
\mathcal{L}_{\mathrm{task}}(\phi,\theta)\;-\;\lambda\,\mathcal{L}_{\mathrm{dom}}(\phi,\psi),
\end{equation}
where $\mathcal{L}_{\mathrm{task}}$ is the (weighted) classification loss and $\mathcal{L}_{\mathrm{dom}}$ is a cross-entropy loss predicting the dataset index $d_i$ from the embedding. The GRL multiplies gradients from the dataset loss by $-\lambda$, discouraging dataset predictability while preserving task predictability.

\paragraph{\textbf{Fine-tuning}}
To test whether limited target-dataset adaptation can reduce dataset-specific shortcuts, we fine-tune FMs' image encoders on downstream tasks.
We initialize $\phi$ from pretrained weights and jointly optimize $\phi$ and $\theta$:
\begin{equation}
\min_{\phi,\theta}\;\frac{1}{N}\sum_{i=1}^N w_{y_i}\,\ell\!\left(y_i, g_\theta(\phi(x_i))\right)
\end{equation}

We perform both full-dataset and balanced fine-tuning experiments. To balance the datasets, we sample $K=100$ labeled examples per class from their training splits with replacement, ensuring class balance within the sampled subset. We perform 5-fold cross-validation to mitigate sampling bias and average performance across models. Because exhaustive tuning of backbone fine-tuning was computationally prohibitive, we treated fine-tuning as a lightweight adaptation experiment. We used fixed hyperparameters (learning rate of $1e-3$, weight decay of $1e-4$, $20$ epochs, and batch size of $8$) and report these results as a proof of concept rather than as an optimized upper bound.  

We also evaluate combined strategies (\textit{e.g.}, \textit{FT + GroupDRO}, \textit{FT + DANN}) by applying GroupDRO and/or DANN during backbone fine-tuning rather than only at the linear-head stage. Unless otherwise stated, the same data splits and checkpoint selection criteria are used as in the fine-tuning setting.

\section{Results}\label{sec:results}

\subsection{Characterizing cross-dataset variability}
To analyze FMs' embeddings under dataset shifts, we focus on mammography imaging, which provides a realistic use case for a multi-institutional medical imaging study and offers numerous publicly available datasets with substantial heterogeneity. We gather mammography datasets from diverse countries and institutions to ensure a representative analysis. Table~\ref{tab:datasets} provides details on the composition of each dataset. 

\begin{table}[t]
    \footnotesize
    \centering
    \caption{Overview of mammography datasets with available scans. The number of samples in training sets is shown in parentheses.} 
    \resizebox{\textwidth}{!}{
    \begin{tabular}{lcccccccccc}
        \hline
          & \textbf{CBIS-DDSM} & \textbf{RSNA} & \textbf{INbreast} &  \textbf{MIAS} & \textbf{CMMD} & \textbf{VinDR} & \textbf{CDD-CESM} & \textbf{KAU-BCMD} & \textbf{MMD} & \textbf{LBMD} \\
         \hline
         Country & US & US/AU & Portugal & UK & China & Vietnam & Egypt & KSA & Iraq & Lebanon \\ 
         Sites & 4 & 2 & 1 & 1 & 2 & 2 & 1 & 1 & 4 & 1\\         
         \hline
         Patients & 1,566 & 11,913 & 115 & 165 & 1,775 & 5,036 & 326 & 478 & 745 & 812 \\
         Scans & 3,568 & 54,706 & 410 & 330 & 3,744 & 20,000 & 1,003 & 2,214 & 745 & 3,473 \\ 
         Age (y) & \textit{N/A} & 59 ± 11 & 57 ± 13 & \textit{N/A} & 47 ± 11 & 44 ± 12 & 49 ± 11 & 49 ± 7 & \textit{N/A} & 58 ± 11 \\
         Cohort (y) & 1980-2000 &  & 2008-2010 & 1989-1991 & 2012-2016 & 2018-2020 & 2019-2021 & 2019-2020 & 2023-2024 & 2021-2022 \\
         Resolution & 4,552×3,056 & 5,355×4,915 & 3,328×4,084 & 1,024×1,024 & 2,294×1,914 & 4,096×3,328 & 2,355×1,315 & 1282×578 & 1920×1080 & 3,584×2,816 \\
         Bit depth & 16 & 16 & 16 & 8 & 8 & 16 & 8 & 8 & 8 & 16 \\
         \hline 
         Diagnosis & $\checkmark$ & $\checkmark$ & - & $\checkmark$ & $\checkmark$ & -& $\checkmark$ & - & $\checkmark$ & $\checkmark$ \\
         Benign & 1,429 (1,105) & 1,811 (1,279) &  & 69 (54) & 1,112 (772) & & 331 (224) &  & 0 & 2,344 (1,602) \\
         Malignant & 1,456 (1,181) & 1,158 (826) &  & 54 (30) & 2,632 (1,842) & & 331 (229) &  & 125 (88) & 2 (0) \\
         \hline 
         Density & $\checkmark$ & $\checkmark$ & $\checkmark$ & $\checkmark$ & - & $\checkmark$ & $\checkmark$ & $\checkmark$ & - & $\checkmark$ \\
        A & 536 (462) & 3,105 (2,215) & 136 (95) & 109 (70) &  & 100 (80) & 8 (0) & 676 (474) &  & 409 (249) \\
        B & 1,373 (1,086) & 12,651 (8,883) & 146 (96) & 104 (78) &  & 1,908 (1,528) & 329 (219) & 1,039 (685) &  & 1,233 (853) \\ 
        C & 1,103 (876) & 12,175 (8,649) & 99 (77) & 117 (82)  &  & 15,292 (12,232) & 515 (365) & 378 (265) &  & 1,156 (835) \\ 
        D & 554 (440) & 1,539 (1,091) & 28 (18) & 0 &  & 2,700 (2,160) & 70 (56) & 121 (87) &  & 187 (139) \\ 
        \hline
    \end{tabular}}\label{tab:datasets}
\end{table}

\paragraph{\textbf{Label distribution}}\label{label-distrib}
To investigate dataset shift, we conduct analyses on the training set at three levels: label distribution, image composition, and feature representation across diverse FMs scenarios. We test for differences in label distributions using $\chi^2$ tests of independence on the contingency tables representing each dataset's class proportions (Supp. Tables S~\ref{stab:chi2-diag} and S~\ref{stab:chi2-dens}). We observe significant differences in the distributions of clinically relevant labels across datasets: breast density ($\chi2 = 181.8$, $p < 0.001$) and breast lesion ($\chi2 = 473.7$, $p < 0.001$), highlighting a source of dataset shift that may complicate cross-dataset generalization and data aggregation.

\begin{figure}[p!]
    \centering
    \adjustbox{valign=t}{
    \begin{subfigure}[t]{0.58\textwidth}
    {\large (A) \\}
        \includegraphics[width=\textwidth]{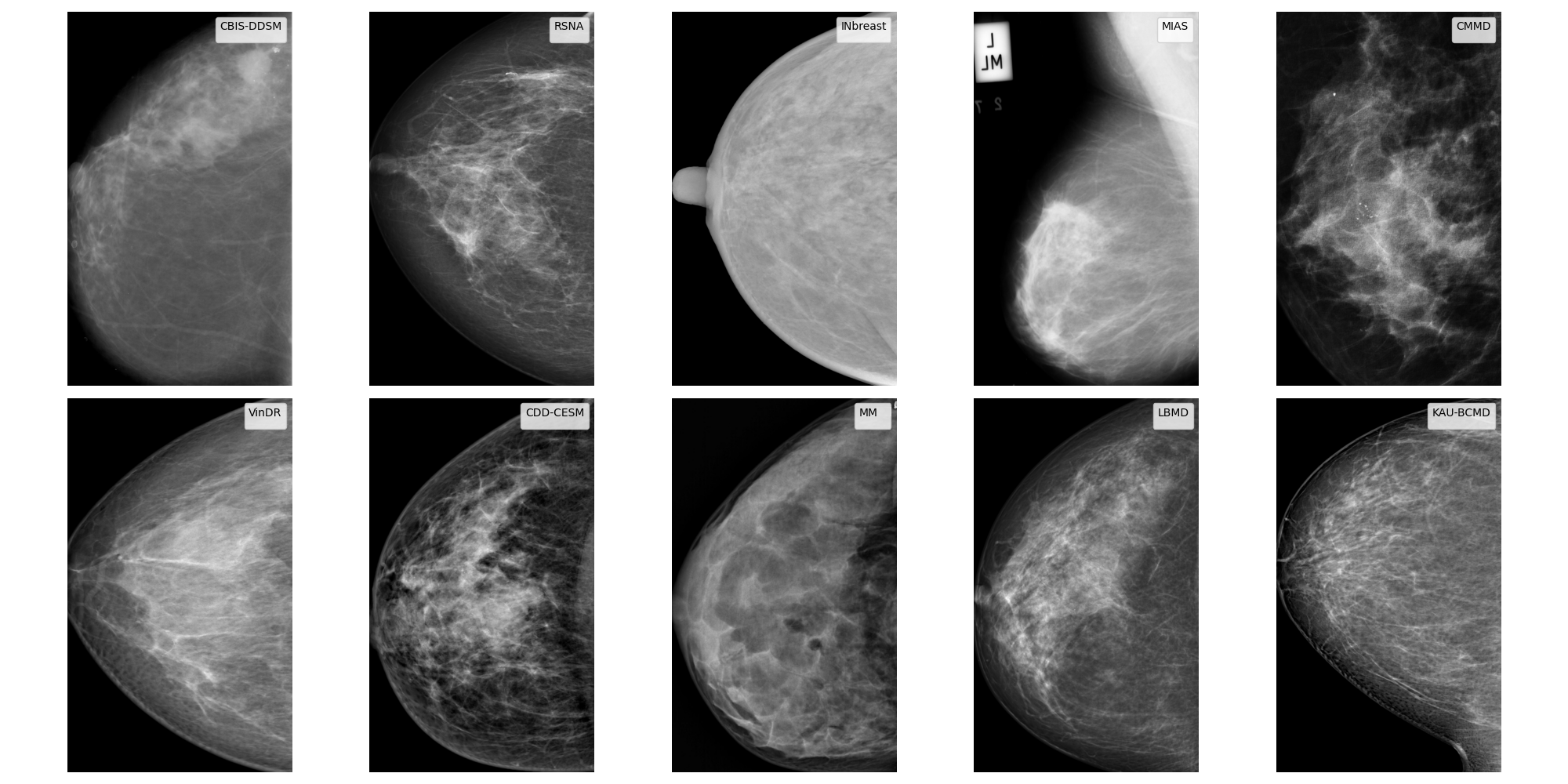}{\\ \large (B) \\}
        \includegraphics[width = \textwidth]{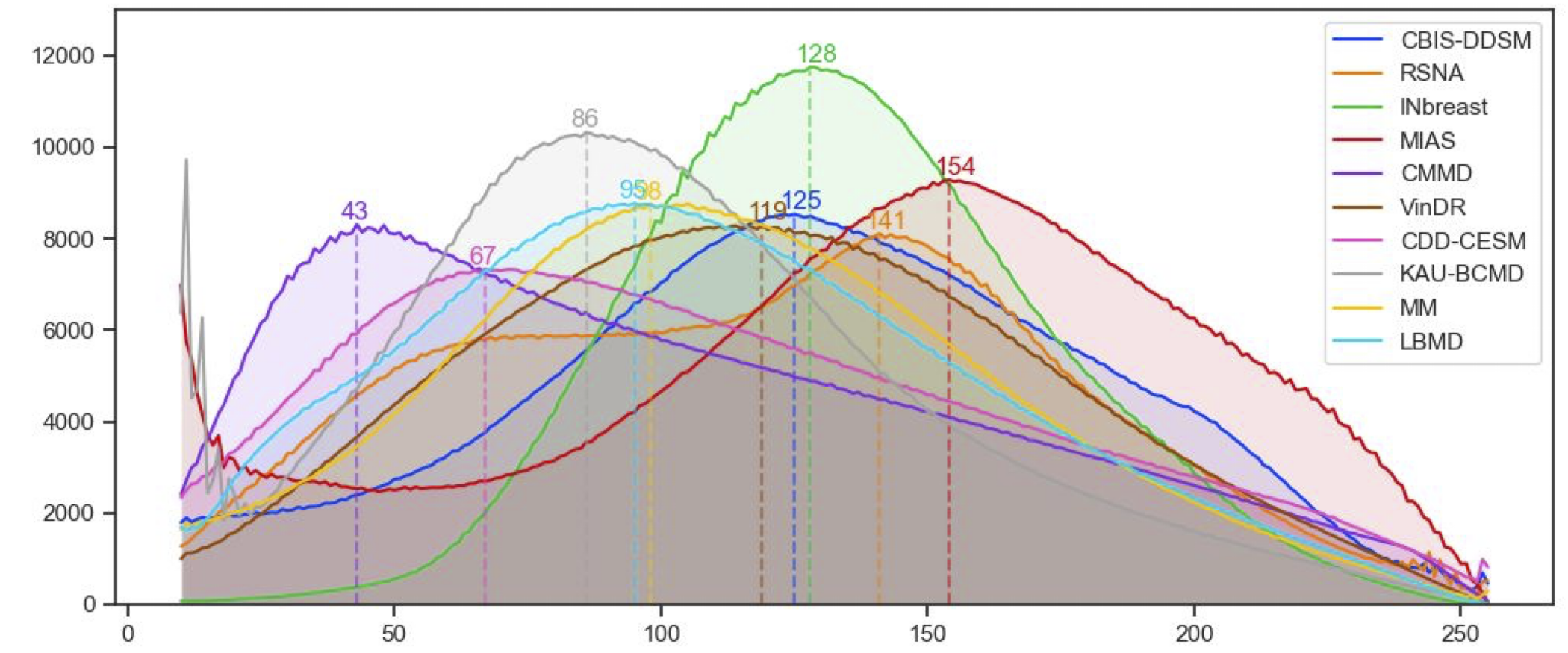}
    \end{subfigure}}
    \begin{subfigure}[t]{0.38\textwidth}
    {\large (C) \\}
        \includegraphics[width=\textwidth]{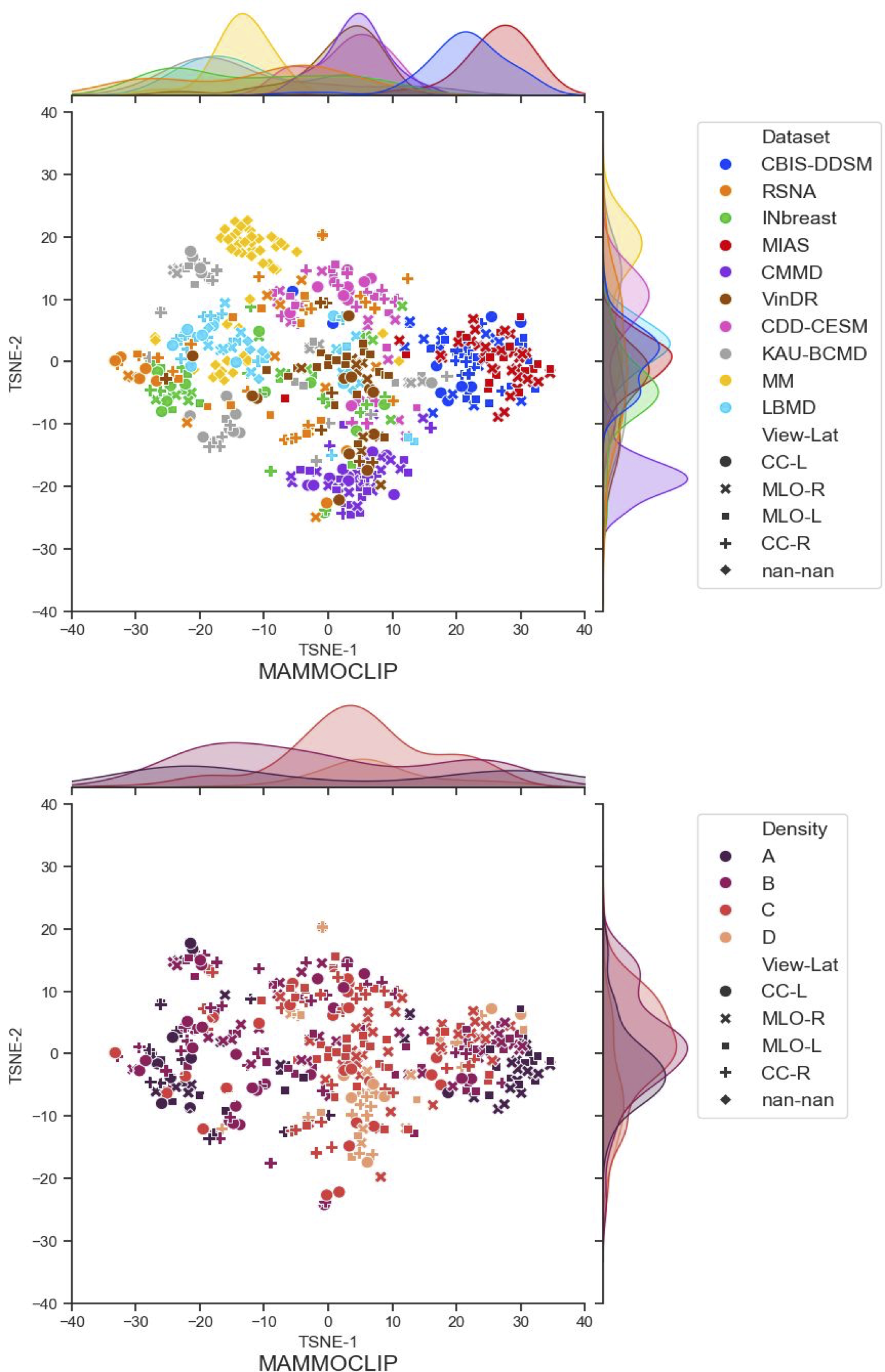}
    \end{subfigure}
    \begin{subfigure}[b]{0.96\textwidth}
    {\large (D) \\}
        \includegraphics[width=\textwidth]{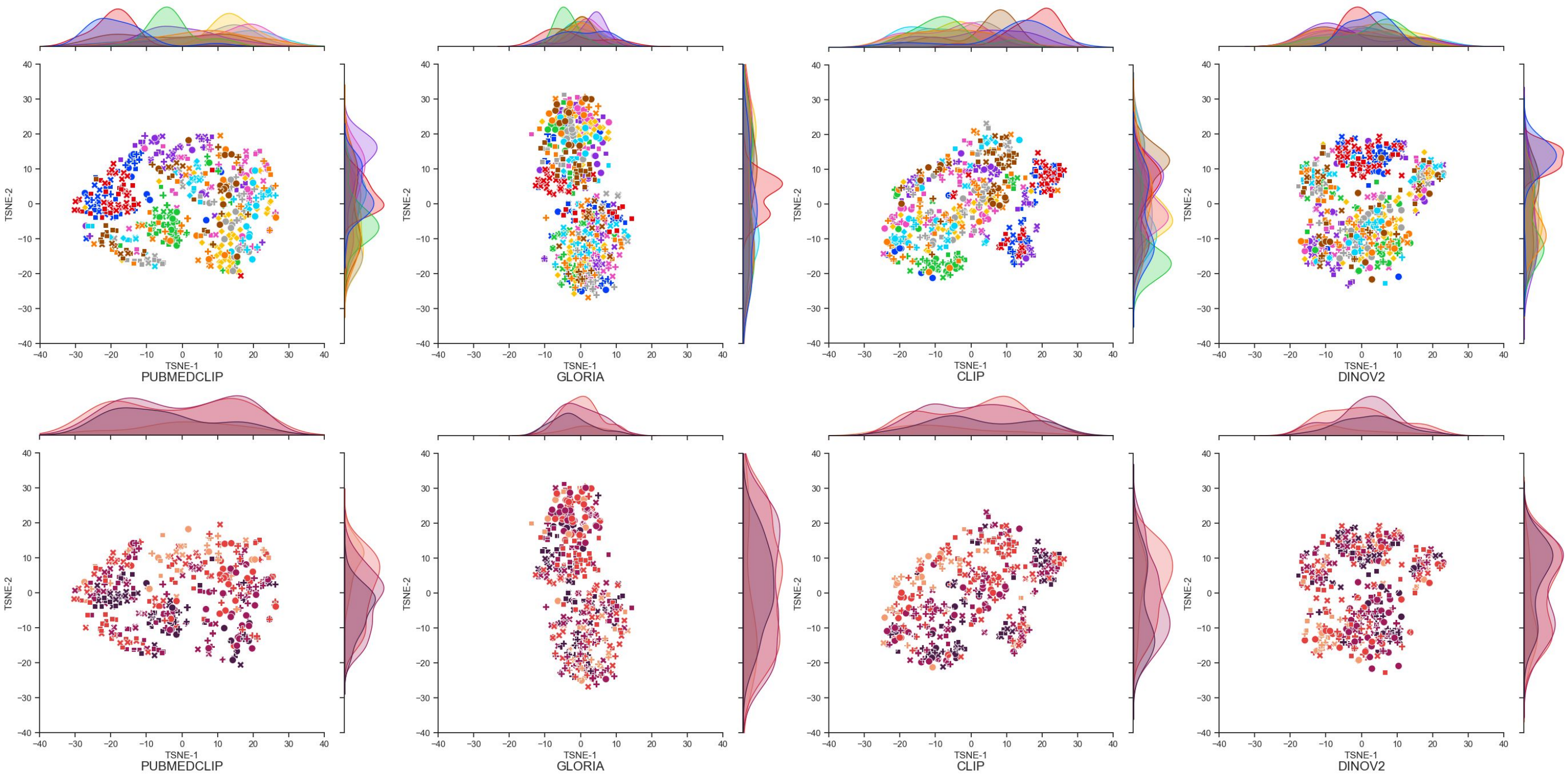} 
    \end{subfigure}
    \caption{\textbf{Dataset heterogeneity and embedding structure across Foundation Models.} (A) Representative preprocessed mammograms (one example per dataset) illustrating variability in appearance across cohorts and acquisition pipelines. (B) Average pixel-intensity histogram computed from 50 randomly sampled images (MLO view only) per dataset (totaling 500 images). Pixel values in the 0–9 range were excluded to minimize the influence of background noise and processing artifacts. Histogram modes are displayed in dashed lines and exhibit substantial differences across datasets. (C) t-SNE visualization of 50 features per dataset extracted from MammoCLIP, color-coded by dataset (top) and breast density (bottom) (D) t-SNE visualization of features extracted from other FMs, from left to right: GLORIA, PubMedCLIP, CLIP, DINOv2, color-coded by dataset (top) and breast density (bottom).}
    \label{fig:dataset-diversity}
\end{figure}

\paragraph{\textbf{Image characteristics}}
To explore dataset shift at the image level, we display a randomly selected breast mammography sample from each dataset (Figure~\ref{fig:dataset-diversity}A). Contrast, sharpness, and overall luminance appear to differ across datasets. Average pixel-intensity histograms for each dataset (across 50 randomly sampled images from each dataset; Figure~\ref{fig:dataset-diversity}B) further confirm this observation and provide an approximation of the underlying pixel-intensity distributions. 

Two dataset clusters emerge based on their modal intensity values (dashed lines), with a marked shift in pixel intensities between clusters (Student's t-test, $p \approx 1e-14$). The datasets from the first cluster exhibit modes below 100 and include CMMD, CDD-CESM, KAU-BCMD, MMD, and LBMD, which are predominantly sourced from underrepresented countries. These datasets also differ in acquisition systems, bit depth, preprocessing history, and cohort composition. Therefore, we cannot attribute this clustering to geographical differences alone. In contrast, widely used benchmark datasets such as VinDR, RSNA, CBIS-DDSM, INbreast, and MIAS form the second cluster, characterized by higher mean pixel intensities (above 120). In~\citep{lu_computing_2007}, results showed that image statistics, especially mean pixel intensity, negatively correlate with breast density. One possible explanation is population-level variation in breast density, which has been reported across demographic groups~\citep{del_carmen_mammographic_2007}. However, in our data, we did not observe a significant correlation between pixel intensity and density, lesion label, or age, and missing metadata prevents a definitive attribution. 

Mean pixel intensities significantly differed (pairwise two-sample Student's \textit{t}-tests, $p < 0.001$) between all dataset pairs, except for: (CBIS-DDSM, MIAS, INbreast) and (CDD-CESM, KAU-BCMD, LBMD), suggesting closer pixel distribution (see Supp. Figure S~\ref{sfig:int-comp}). Similarities likely stem not only from geographic proximity but also from variations in imaging technology (\textit{e.g.}, MIAS and CBIS-DDSM contain screen-film mammograms, known for reduced contrast resolution and differing exposure characteristics~\citep{lewin_clinical_2002}, while other datasets are derived from full-field digital mammography systems). These findings indicate image-level heterogeneity across datasets, likely reflecting a combination of acquisition, digitization, post-processing, and cohort-related factors that cannot be fully disentangled with the available metadata.

\paragraph{\textbf{Feature embeddings}}
When reusing FMs as feature extractors, the resulting embeddings can encode not only clinically relevant information but also sensitive attributes such as acquisition and demographic artifacts. We investigate how different FMs encode mammography images and how dataset shift is reflected in these embeddings. We passed the preprocessed images to five representative FMs drawn from recent reviews~\citep{paschali_foundation_2025,moor_foundation_2023} and selected to cover three practically relevant categories of pretrained image encoders rather than to exhaustively benchmark all available FMs~\citep{zhang2025biomedclipmultimodalbiomedicalfoundation}. Figure~\ref{fig:dataset-diversity}C-D presents t-SNE-based analyses of FM-extracted features, providing insight into which factors of variation (\textit{e.g.}, dataset, breast density) are captured by each FM. The t-SNE visualizations reveal distinct clustering patterns across FMs, suggesting that different encoders may emphasize different sources of variation. There is no visible clustering by view (cranio-caudal (CC) or medio-lateral oblique (MLO)) for MammoCLIP features (Figure~\ref{fig:dataset-diversity}C), consistent with its multi-view learning strategy. In contrast, GLORIA appears to encode the laterality information (left or right breasts), with features corresponding to samples from the same laterality grouped (Figure~\ref{fig:dataset-diversity}D, second column). Dataset-based clustering is apparent in the feature visualization of several FMs. In the MammoCLIP embeddings (Figure~\ref{fig:dataset-diversity}C, top), features from the same dataset cluster tightly together. Similar but less pronounced patterns are observed in PubMedCLIP, CLIP, and DINOv2, with MIAS and CBIS-DDSM features clustering particularly closely, consistent with prior observations of their similar pixel-intensity distributions. Interestingly, breast density appears to influence the feature space in MammoCLIP (Figure~\ref{fig:dataset-diversity}C, bottom). A continuous gradient is observed along the first t-SNE component, ranging from low- to high-density breasts, suggesting that this attribute correlates with the embeddings in a smooth, interpretable manner. However, we cannot conclude whether MammoCLIP's task-specific pretraining encourages the encoding of clinically relevant information, or whether this observation is due to dataset-specific attributes, as density distributions differ significantly across datasets (see~\ref{label-distrib}). Breast lesion labels did not seem to influence the embeddings for any of the FMs (see Supp. Figure S~\ref{sfig:tsne-diag}).

\subsection{Dataset-dependent behavior in unified classifiers}
Multi-institutional studies often aim to improve generalization by increasing sample size and diversity through dataset aggregation. However, datasets exhibit notable differences in image appearance, class distributions, and feature representations (Figure~\ref{fig:dataset-diversity}), raising the possibility that models trained on aggregated datasets learn decision rules that are unevenly transferable across datasets and partially aligned with dataset-associated signal. Here, we train classifiers on top of FM-extracted features for two clinically relevant tasks: breast lesion and breast density classification. 

\begin{table}[b]
\centering
\footnotesize
\caption{\textbf{Aggregated performance masks disparities across datasets}. Average weighted F1-score (± standard deviation) for unified classifiers trained on aggregated datasets with 5-fold cross-validation (CV) to distinguish breast lesion (``Healthy'', ``Benign'', and ``Malignant'' samples), or breast density (BI-RADS A-D scores). Performance is evaluated for each Foundation Model (FM) on the test set of each individual dataset. Overall performance is computed across all test samples. Stratified performance is the average of individual dataset test sets' F1-scores. \textbf{Boldface} marks the top performance across FMs. \newline $**$ indicates statistical significance at $p<0.001$. \textsuperscript{+} indicates reported accuracy instead of F1-score.}
\resizebox{\textwidth}{!}{
    \begin{tabular}{llccccc}
         \hline
         {Dataset} & {Baseline} & {MammoCLIP} & {PubMedCLIP} & {GLORIA} & {CLIP} & {DINOv2} \\
         \hline
         & \multicolumn{6}{c}{\textbf{Breast lesion}} \\ 
         \hline
         CBIS-DDSM & {0.84}~\citep{das_breast_2023} & \textbf{0.48} \tiny \it (± 0.014) & 0.44 \tiny \it (± 0.011) & 0.42 \tiny \it (± 0.003) & 0.43 \tiny \it (± 0.005) & 0.43 \tiny \it (± 0.013) \\
        RSNA & {0.55}~\citep{rsna} & \textbf{0.62} \tiny \it (± 0.002) & 0.61 \tiny \it (± 0.001) & 0.61 \tiny \it (± 0.004) & 0.62 \tiny \it (± 0.001) & 0.61 \tiny \it (± 0.002) \\
        MIAS & {0.97}~\citep{agnes_classification_2019} & \textbf{0.40} \tiny \it (± 0.011) & 0.19 \tiny \it (± 0.018) & 0.21 \tiny \it (± 0.008) & 0.23 \tiny \it (± 0.037) & 0.27 \tiny \it (± 0.034) \\
        CMMD & {0.82}~\citep{bobowicz_attention-based_2023}  & \textbf{0.56} \tiny \it (± 0.009) & 0.47 \tiny \it (± 0.007) & 0.50 \tiny \it (± 0.004) & 0.47 \tiny \it (± 0.007) & 0.49 \tiny \it (± 0.003) \\
        CDD-CESM & {0.78}~\citep{hassan_yolo-based_2024} & \textbf{0.45} \tiny \it (± 0.018) & 0.45 \tiny \it (± 0.012) & 0.42 \tiny \it (± 0.018) & 0.44 \tiny \it (± 0.013) & 0.37 \tiny \it (± 0.009) \\
        MMD & - & \textbf{0.88} \tiny \it (± 0.014) & 0.85 \tiny \it (± 0.008) & 0.71 \tiny \it (± 0.021) & 0.80 \tiny \it (± 0.012) & 0.82 \tiny \it (± 0.013) \\
        LBMD & - &  \textbf{0.54} \tiny \it (± 0.008) & 0.53 \tiny \it (± 0.007) & 0.52 \tiny \it (± 0.010) & 0.54 \tiny \it (± 0.009) & 0.53 \tiny \it (± 0.006) \\
         \hline
         Overall & & \textbf{0.63} \tiny \it (± 0.004) & 0.61 \tiny \it (± 0.002) & {0.56} \tiny \it (± 0.004) & 0.61 \tiny \it (± 0.002) & 0.58 \tiny \it (± 0.002) \\
         Stratified & & \textbf{0.56} \tiny \it (± 0.004) & 0.51 \tiny \it (± 0.005) & 0.49 \tiny \it (± 0.004) & 0.51 \tiny \it (± 0.004) & 0.50 \tiny \it (± 0.006) \\
         \hline
         Difference & & -9.6\%$**$ & -14.75\%$**$ & -12.5\%$**$ & -14.75\%$**$ & -13.7\%$**$ \\ 
         \hline
         \hline
         & \multicolumn{6}{c}{\textbf{Breast density}} \\
         \hline 
         CBIS-DDSM & {0.98}~\citep{salama_deep_2021} & \textbf{0.62} \tiny \it (± 0.006) & 0.58 \tiny \it (± 0.006) & 0.47 \tiny \it (± 0.003) & 0.57 \tiny \it (± 0.009) & 0.55 \tiny \it (± 0.004) \\ 
          RSNA & - & \textbf{0.77} \tiny \it (± 0.003) & 0.76 \tiny \it (± 0.001) & 0.68 \tiny \it (± 0.005) & 0.73 \tiny \it (± 0.003) & 0.69 \tiny \it (± 0.004) \\
         INbreast & {0.77\textsuperscript{+}}~\citep{rampun_breast_2020} & \textbf{0.45} \tiny \it (± 0.016) & 0.44 \tiny \it (± 0.020) & 0.24 \tiny \it (± 0.009) & 0.45 \tiny \it (± 0.023) & 0.29 \tiny \it (± 0.021) \\
        MIAS & {0.82\textsuperscript{+}}~\citep{rampun_breast_2020} & \textbf{0.60} \tiny \it (± 0.039) & 0.52 \tiny \it (± 0.014) & 0.57 \tiny \it (± 0.012) & 0.47 \tiny \it (± 0.018) & 0.49 \tiny \it (± 0.028) \\
        VinDR & {0.75}~\citep{ozic_approach_2023} & \textbf{0.85} \tiny \it (± 0.004) & 0.82 \tiny \it (± 0.005) & 0.77 \tiny \it (± 0.008) & 0.82 \tiny \it (± 0.008) & 0.80 \tiny \it (± 0.004) \\
        CDD-CESM & - & \textbf{0.73} \tiny \it (± 0.015) & 0.69 \tiny \it (± 0.009) & 0.65 \tiny \it (± 0.011) & 0.71 \tiny \it (± 0.009) & 0.64 \tiny \it (± 0.004) \\
        KAU-BCMD & - & \textbf{0.56} \tiny \it (± 0.005) & 0.53 \tiny \it (± 0.006) & 0.41 \tiny \it (± 0.005) & 0.52 \tiny \it (± 0.006) & 0.46 \tiny \it (± 0.005) \\
        LBMD & - & \textbf{0.70} \tiny \it (± 0.003) & 0.67 \tiny \it (± 0.008) & 0.53 \tiny \it (± 0.005) & 0.66 \tiny \it (± 0.007) & 0.60 \tiny \it (± 0.004) \\
        \hline 
        Overall & & \textbf{0.72} \tiny \it (± 0.001) & 0.69 \tiny \it (± 0.002) & 0.60 \tiny \it (± 0.002) & 0.68 \tiny \it (± 0.003) & 0.63 \tiny \it (± 0.003) \\
        Stratified & & \textbf{0.66} \tiny \it (± 0.006) & 0.63 \tiny \it (± 0.005) & 0.54 \tiny \it (± 0.003) & 0.62 \tiny \it (± 0.004) & 0.57 \tiny \it (± 0.006) \\ 
        \hline
        Difference & & -8.3\%$**$ & -8.7\%$**$ & -8.3\%$**$ & -8.9\%$**$ & -10.9\%$**$ \\
        \hline 
    \end{tabular}}
    \label{tab:f1-score-aggreg}
\end{table} 

Table~\ref{tab:f1-score-aggreg} shows the performance of linear classifiers trained on features from aggregated datasets (referred to as unified classifiers), averaged across 5-fold cross-validation. MammoCLIP yielded the highest numerical weighted F1-scores among the evaluated encoders (see Table~\ref{tab:f1-score-aggreg}, \textit{e.g.}, PubMedCLIP, with average overall improvements in weighted F1-score of 2.4\% for breast lesions and 3.0\% for breast density, GLORIA (10.3\% and 15.8\%), CLIP (2.2\% and 5.9\%), and DINOv2 (7.4\% and 10.9\%)). Although differences across FMs were not statistically significant at $p < 0.05$. 

The reported performance remains far from the baseline metrics reported in recent papers~\citep{das_breast_2023,rsna,agnes_classification_2019,truong_delving_2024,hassan_yolo-based_2024,salama_deep_2021,rampun_breast_2020,ozic_approach_2023}. However, the aim of this study is to elucidate the impact of dataset shift on embeddings and surrogate classification tasks, and not to evaluate the performance of FMs for a particular clinical task. In addition, our results are not directly comparable to theirs. Our analysis focuses on relative behavior within a fixed pipeline: pooled versus dataset-stratified performance and the persistence of dataset-dependent failure modes across encoders. These baseline metrics are provided as contextual reference points and should not be interpreted as head-to-head comparisons, because they differ in dataset splits, preprocessing, model architecture, training objectives, and label definitions. In \citep{agnes_classification_2019}, a CNN with multiscale filters was trained from scratch to capture detailed breast tissue patterns on the MIAS dataset. The RSNA challenge-winning solution~\citep{rsna} fine-tunes an ensemble of EfficientNet and ResNet classifiers with heavy data augmentation and label smoothing. Similarly, \citep{rampun_breast_2020} used texture-based analysis and handcrafted feature extraction methods explicitly tailored for density classification. 

\begin{figure}[p]
\centering
\footnotesize
\begin{subfigure}[t]{1.\textwidth}
{{\large (A)} \hspace{6.2cm} Average Odds Differences \\ } 
{\hspace*{3cm} Breast lesion \hspace{7cm} Breast density \\}
\includegraphics[width=0.52\textwidth]{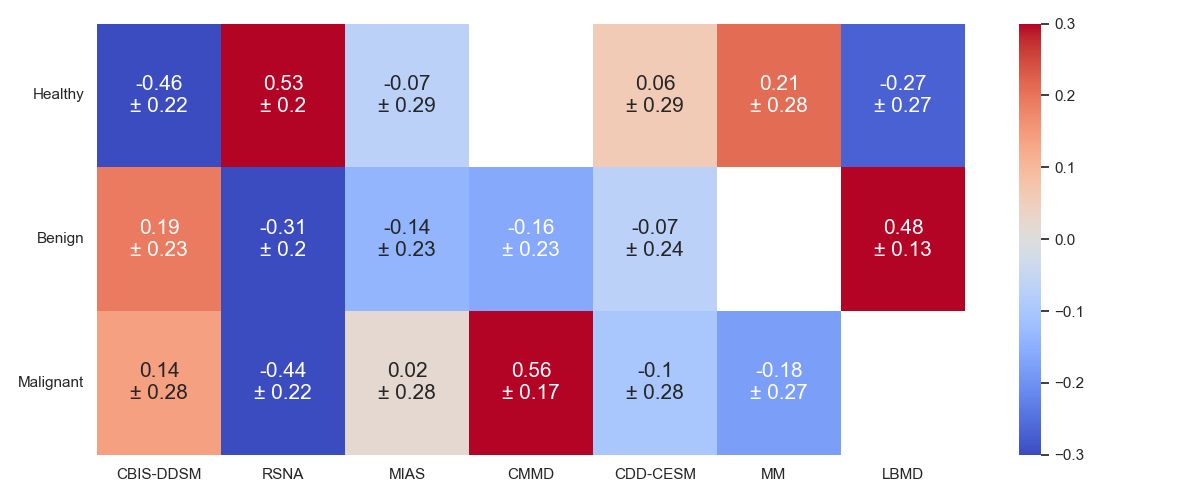}
\includegraphics[width=0.52\textwidth]{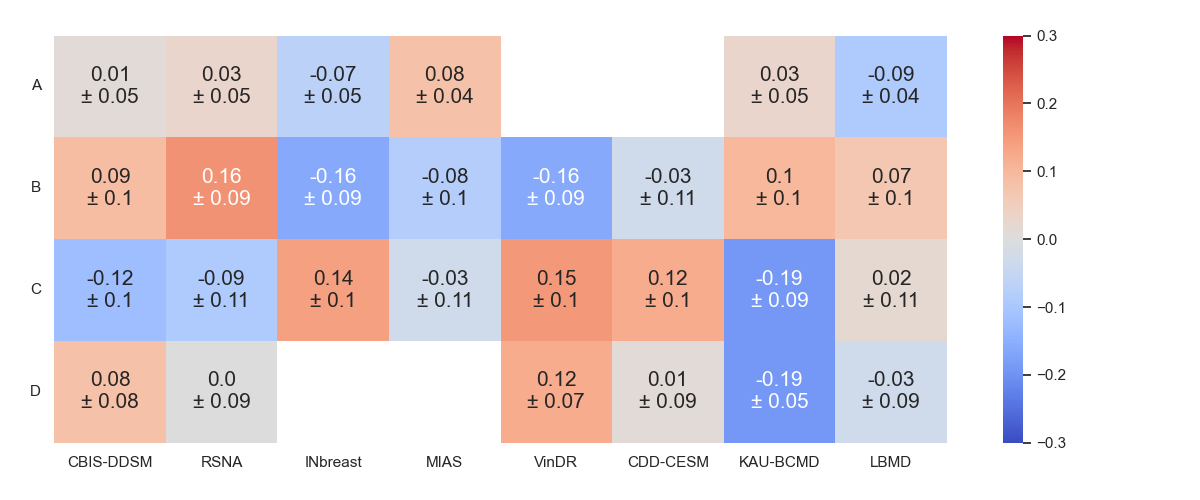}
\end{subfigure} 
\vspace{0.3cm}\\
\begin{subfigure}[t]{1\textwidth}
{\large (B) \\ }
\includegraphics[width=0.48\textwidth]{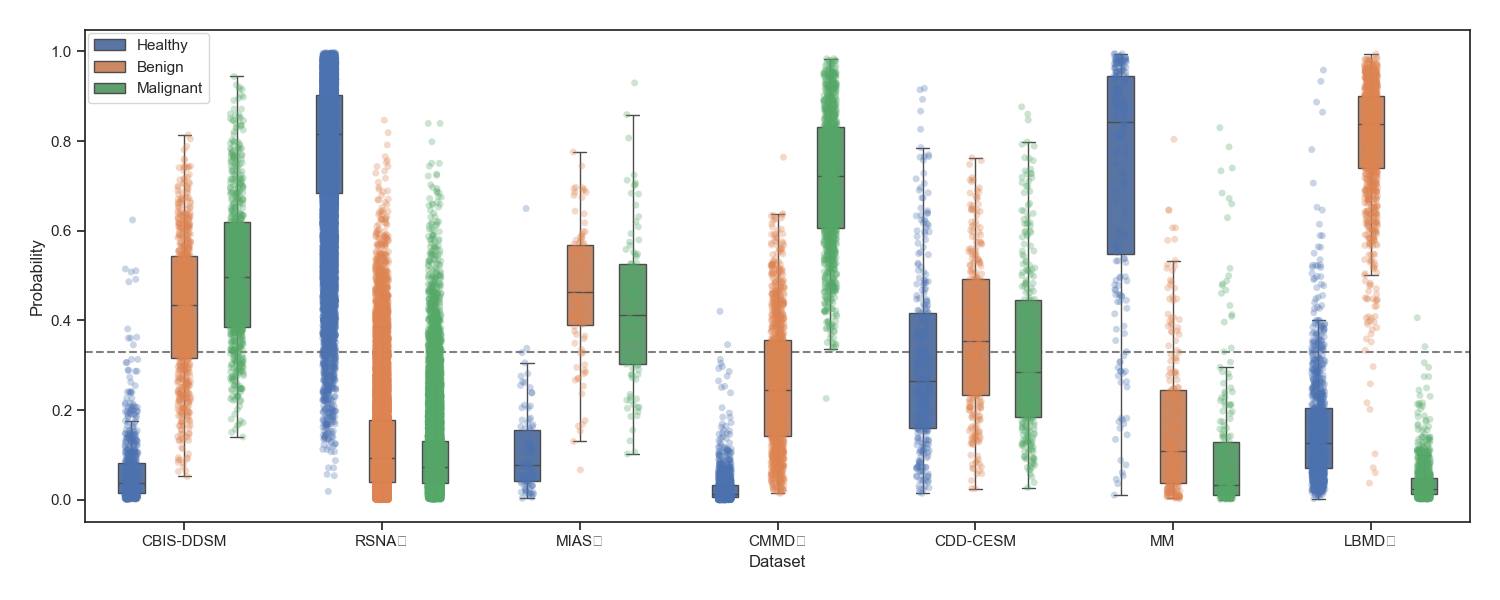}
\hspace*{0.4cm}
\includegraphics[width=0.48\textwidth]{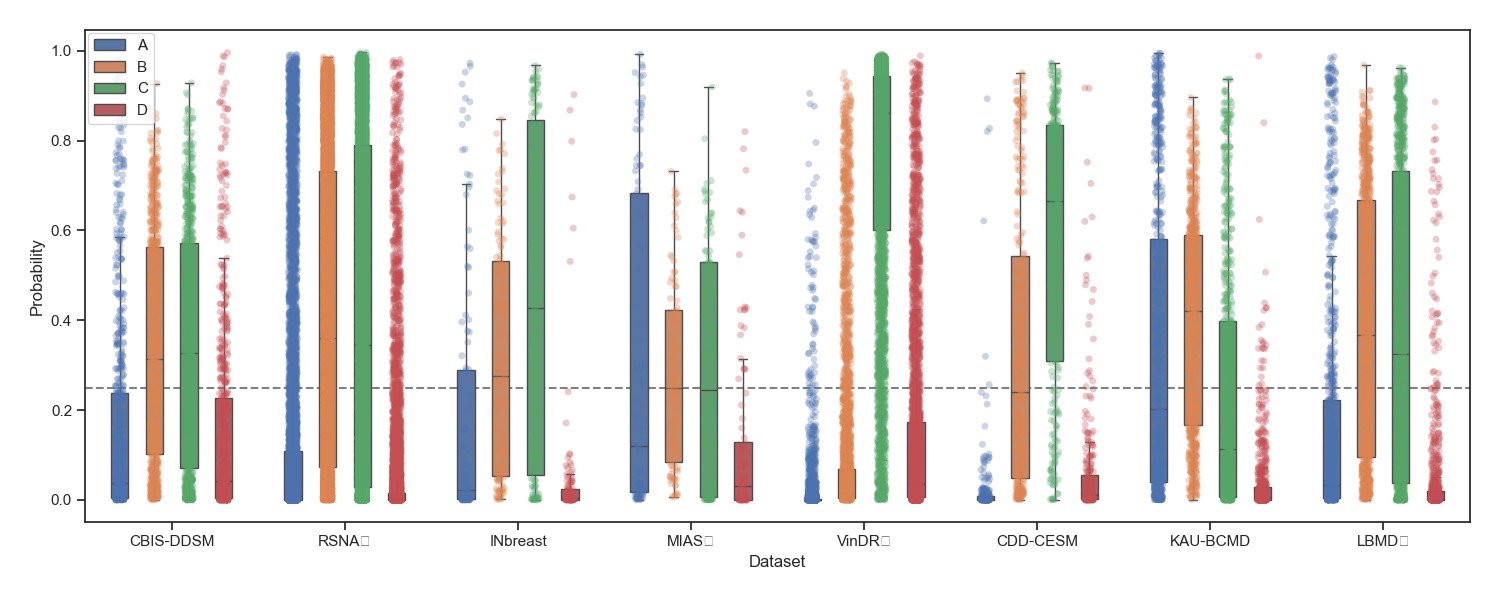}
\end{subfigure}
\vspace{0.3cm} \\
\begin{subfigure}[t]{1\textwidth}
{{\large (C) \\} \hspace*{0.4cm}CBIS-DDSM \hspace{0.9cm} RSNA \hspace{1.5cm} MIAS \hspace{1.5cm} CMMD \hspace{1cm} CDD-CESM \hspace{1.2cm} MMD \hspace{1.5cm} LBMD\\ }
\includegraphics[width=0.14\textwidth]{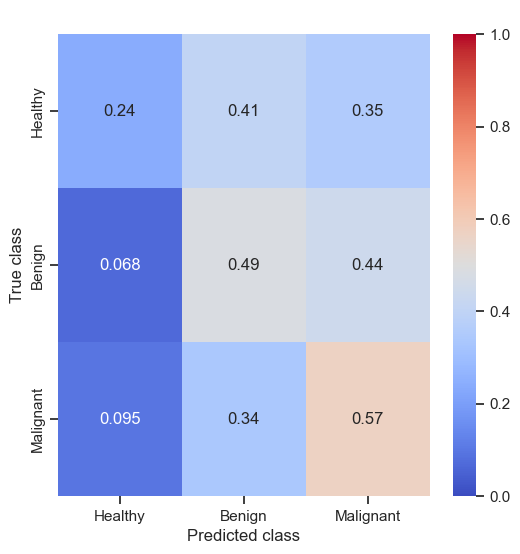} 
\includegraphics[width=0.14\textwidth]{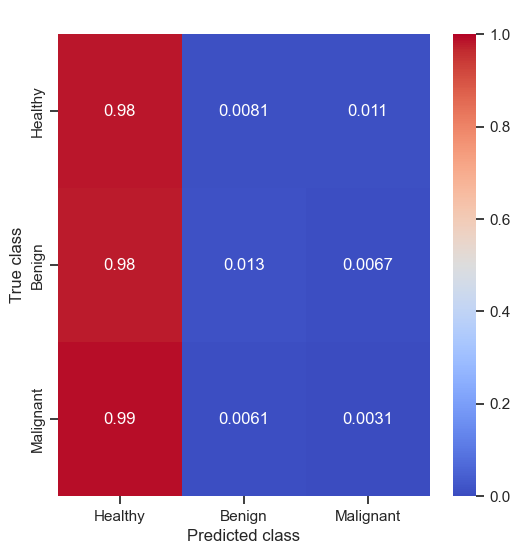} 
\includegraphics[width=0.14\textwidth]{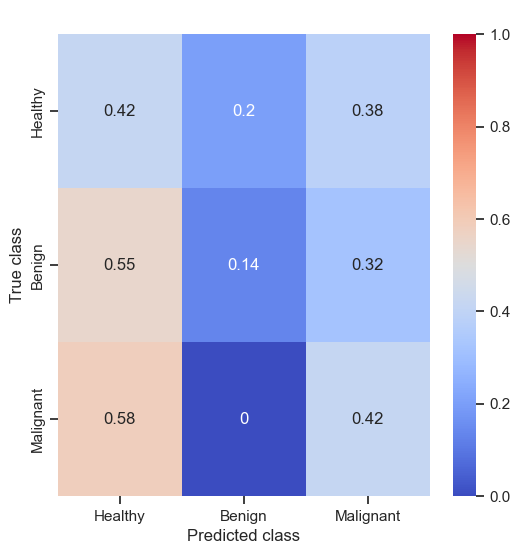} 
\includegraphics[width=0.14\textwidth]{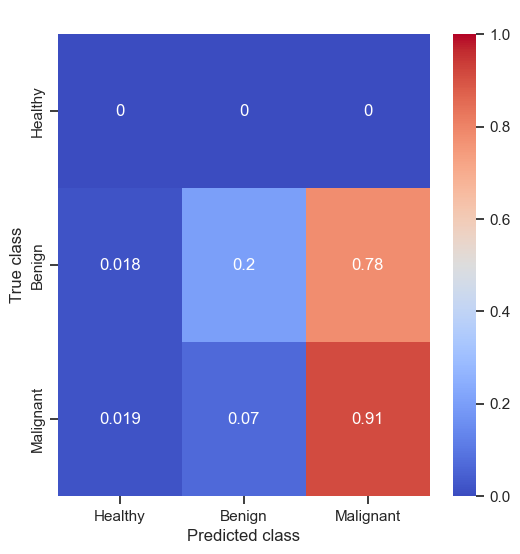} 
\includegraphics[width=0.14\textwidth]{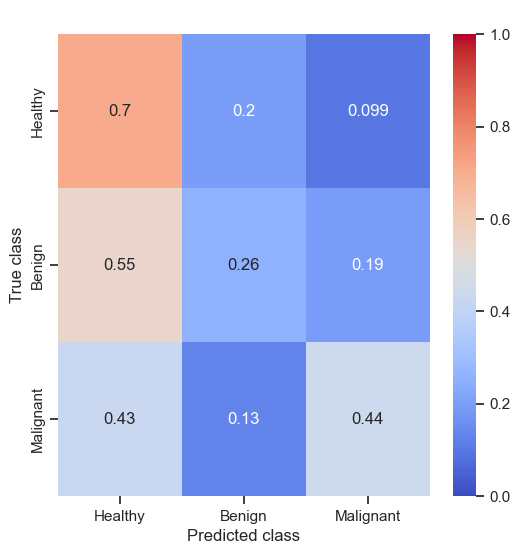} 
\includegraphics[width=0.14\textwidth]{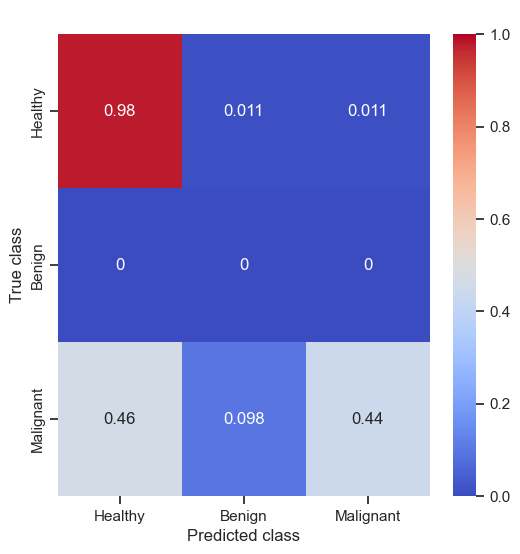} 
\includegraphics[width=0.14\textwidth]{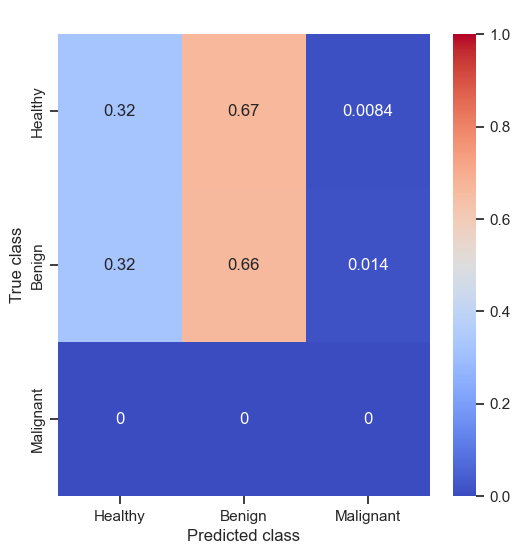} 
\end{subfigure}
\vspace{0.3cm} \\
\begin{subfigure}[t]{1\textwidth}
{\large (D) \\}
\includegraphics[width=\textwidth]{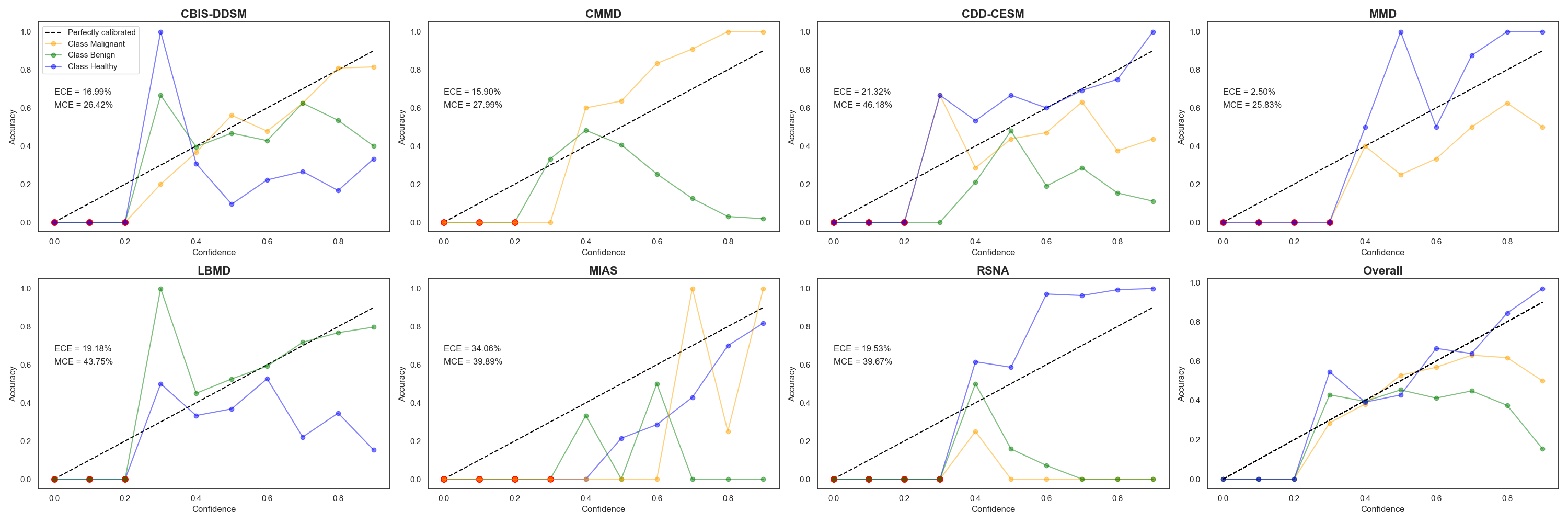}
\end{subfigure}
\caption{\textbf{Aggregating datasets reveals dataset-dependent behavior under dataset shift.} (A) Dataset-level disparity of the Unified classifier, shown as heatmaps of Average Odds Difference (AOD) and Equal Opportunity Difference (EOD) computed per dataset and per class relative to the pooled remainder (0 indicates no disparity). Left: lesion task; Right: density task. (B) Distributions of predicted class probabilities for each dataset (each dot = one test sample; boxplots summarize the distribution). The dashed line at 0.33 and 0.25 highlights uniform-probability reference levels for the three-class lesion and four-class density tasks, respectively. (C) Per-dataset confusion matrices for the Unified lesion classifier evaluated on each dataset test set (shown for datasets providing lesion labels), normalized per row / true labels. (D) Class-wise calibration curves for breast lesion classification with the Unified classifier. Expected calibration error (ECE) and maximum calibration error (MCE) are reported in each panel.}
\label{fig:aggregation}
\end{figure}

In each FM and task, we observe performance disparities across individual datasets, \textit{e.g.}, for MammoCLIP on the breast lesion task, weighted F1-scores ranging from 0.40 for MIAS to 0.88 for MMD. These disparities are not captured by the pooled metric alone: for MammoCLIP lesion classification, the overall weighted F1-score was 0.63, whereas the dataset-stratified average was 0.56 (9.6\% lower, $p<0.001$), indicating that pooled evaluation overestimates performance consistency across datasets. 

We further investigate these disparities with fairness metrics across datasets, \textit{i.e.,} Average Odds Difference (AOD) and Equal Opportunity Difference (EOD) (Figure~\ref{fig:aggregation}A, Sup. Figure~\ref{sfig:fairness}). For breast lesion classification, these two metrics exhibit large deviations from zero for specific dataset-class combinations (\textit{e.g.,} AOD=0.53 and EOD=0.45 for ``Healthy'' samples in RSNA, indicating higher true-positive and false-positive rates in this subgroup). We hypothesize that predicted class probabilities vary systematically with dataset membership, even when the true label is fixed. This dataset-dependent behavior is reflected in the per-dataset confusion matrices (Figure~\ref{fig:aggregation}C), where predictions concentrate on a subset of classes for each dataset, in the per-dataset class probability distributions (Figure~\ref{fig:aggregation}B), which show near-zero probabilities for certain classes in specific datasets (the dashed lines at 33\% and 25\% indicate the uniform-probability reference levels for the three-class lesion and four-class density tasks, respectively), and in the per-dataset calibration curves where, inside each dataset, the classifier is over-confident for certain classes (\textit{e.g.}, ``Healthy'' samples for RSNA) and under-confident for others (\textit{e.g.}, ``Benign'' and ``Malignant'' for RSNA). 

Together, these results suggest that, under substantial cross-dataset variability, unified training exhibits strong dataset-dependent behavior, consistent with vulnerability to shortcut-like behavior, in which dataset-associated structure may be more accessible to the classifier than a uniformly transferable clinical signal. However, our analyses do not localize which specific acquisition or preprocessing artifacts drive this behavior: the results indicate the presence of strong dataset-dependent behaviors, not their causal mechanism.

Similar yet less pronounced performance disparities across datasets are visible in the breast density task. Breast density seems to correlate with MammoCLIP features (Figure~\ref{fig:dataset-diversity}C), whereas this is not the case for breast lesions, which may explain the more stable performance across datasets. Apart from differences in feature embeddings, other factors can explain these disparities, such as class imbalance (\textit{e.g.}, a significant label imbalance in CBIS-DDSM compared to a lower imbalance in MMD for breast lesions, which might explain the classifier's better performance on that dataset). Density classification also exhibits smaller dataset-dependent behavior (AOD/EOD closer to zero in  Figure~\ref{fig:aggregation}A), with residual outliers such as class A in VinDR and class D in KAU-BCMD. Errors largely occurred between adjacent density categories (Supp. Figure S~\ref{sfig:conf-dens}), consistent with the ordinal structure of density and suggesting that the representation captures more density-related signal than lesion-related signal across datasets. 

To further highlight this dataset-dependent behavior, we performed control experiments on the breast lesion and breast density classification tasks (see Supp. Table S~\ref{stab:random}. First, we trained a dataset-only baseline using only a one-hot encoding of dataset identity as input, without access to image features. This baseline achieved a weighted-F1 score of 0.48 for breast lesion and 0.33 for breast density, compared with 0.63 and 0.72 for the unified classifier trained on MammoCLIP's embeddings. Second, we randomly permuted clinical labels \emph{within} each dataset, which disrupts the image-level correspondence between mammograms and clinical labels while preserving dataset-specific class priors. The resulting classifier still achieved a weighted-F1 score of 0.61 (± 0.003) for breast lesion classification, averaged across 5-fold cross-validation. No significant difference has been found between the two models' performance at the $p<0.05$ level. The relatively small gap between the standard and permuted-label settings suggests that dataset-specific label priors and dataset-identifying features account for a substantial portion of the observed performance difference. However, since datasets exhibit a large class imbalance, full permutation is not feasible. Therefore, a substantial part of the train set retains its true label, which might also contribute to performance. For breast density classification, the classifier trained on permuted labels achieves a significantly lower ($p<0.001$) performance than the unified model, with a weighted-F1 score of 0.48 (± 0.005).

\subsection{Evaluating the risk of shortcut-like behavior in FMs embeddings}

Unified classifiers trained on FMs embeddings, while exhibiting high pooled performance, show dataset-dependent behaviors with large performance discrepancies across datasets. While we cannot directly prove the causal mechanism underlying these behaviors, we introduce an evaluation protocol to measure the risk of shortcut-like behavior in the feature space. We use three metrics: a proxy for univariate mutual information (proxy MI), a Dataset Discriminability Score (DDS), and a measure of separability in embedding space with Maximum Mean Discrepancy (MMD). 

\paragraph{\textbf{Proxy MI}}
With this metric, we aim to investigate whether feature representations contain more dataset-specific attributes than task-relevant signals, to understand the extent to which cross-dataset performance disparities may arise from reliance on spurious features rather than genuine variation in task-relevant information across datasets. We use a \emph{univariate proxy MI} between individual embedding dimensions and the target labels. Specifically, we compute the MI between each feature dimension and (i) lesion diagnosis, (ii) breast density, and (iii) dataset identity, and report the mean MI of the top-50 dimensions for each target (Figure~\ref{fig:mitigation} and Supp. Table S~\ref{stab:top50-mi}). For MammoCLIP, across all samples, the top-50 MI proxy is higher for dataset identity (0.33) than for breast density (0.18) and lesion diagnosis (0.06), suggesting that dataset labels are more readily recoverable from the embedding than lesion labels. Across datasets, the top-50 proxy MI for lesion diagnosis varies: \textit{e.g.}, elevated for CBIS-DDSM (0.19) and MMD (0.15), and below 0.1 on other datasets such as RSNA (0.01) and CDD-CESM (0.07). We found no correlation between proxy MI and F1 scores across datasets using the unified classifier. Similarly, the proxy MI for breast density varies across datasets (from 0.15 in VinDR to 0.36 in CBIS-DDSM) and does not seem to correlate with classification performance. Within the limits of this univariate proxy, we did not observe evidence that variation in task-related information alone explains the cross-dataset performance disparities. The superiority of proxy MI for breast density, where dataset-dependent behavior is less important, over lesion labels suggests that a low signal-to-shortcut ratio might increase vulnerability. 

\paragraph{\textbf{Dataset Discriminability Score (DDS)}}
With this metric, we aim to quantify how readily a classifier can exploit information about the dataset in the features (DDS, Figure~\ref{fig:mitigation}C). A high value indicates that the dataset identity is linearly recoverable and therefore accessible to downstream classifiers. This increases the risk of shortcuts, although it does not, by itself, prove that the task classifier relies on this information. The DDS computed from features extracted from frozen MammoCLIP is relatively high, ranging from 0.95 to 0.98 across folds.

\paragraph{\textbf{Maximum Mean Discrepancy (MMD)}}
With this metric, we aim to quantify dataset and class separability in the embedding space to assess the extent to which representations are driven by dataset-specific structure versus task-relevant signals. Using the maximum mean discrepancy (MMD; Figure~\ref{fig:mitigation}B) as a measure of separability, we report cross-dataset MMD (lower indicates reduced dataset separation) and cross-class MMD (higher indicates stronger lesion separability). Features extracted from frozen MammoCLIP exhibit low lesion MMD (0.03) despite a non-negligible dataset MMD (0.19), consistent with limited lesion separability relative to the dataset structure. We also observe a higher breast density MMD (0.21), indicating stronger density separability than lesion separability. These results, and especially the differences between the two tasks, indicate that a high task-to-dataset signal imbalance, \textit{i.e.}, low sample separability between classes and low mutual information with the task, might encourage dataset-dependent behavior. \\

Overall, these diagnostics indicate that dataset identity and breast density are more readily recoverable from frozen MammoCLIP embeddings than lesion type, particularly under linear and univariate probes. This is reflected in a larger distance between samples from the same label across different datasets, whereas we observe a smaller distance between samples from different labels. Under such conditions, satisfactory pooled performance should be interpreted cautiously and complemented with dataset-stratified evaluation and shortcut-risk diagnostics. 

\subsection{Sequential decomposition reveals strong label-dataset entanglement}
\begin{figure}[t]
    \centering
\begin{subfigure}[t]{\textwidth}
{\large (A)} \\
\resizebox{\textwidth}{!}{
\begin{tabular}{c|cc|cc|c|cc|cc}
\hline
 & \multicolumn{2}{c|}{\textbf{MMD}} & \multicolumn{2}{c|}{\textbf{Proxy MI}} & \textbf{DDS} & \multicolumn{2}{|c}{\textbf{MMD}} & \multicolumn{2}{|c}{\textbf{Proxy MI}} \\
 & Dataset $\downarrow$ & Lesion $\uparrow$ & Dataset $\downarrow$ & Lesion $\uparrow$ & $\downarrow$ & Dataset $\downarrow$ & Density $\uparrow$ & Dataset $\downarrow$ & Density $\uparrow$\\
\hline
Unified & 0.19 & 0.03 & 0.33 & 0.07 & 0.97 \tiny \it (0.0032) & 0.21 & 0.06 & 0.37 & 0.18 \\
\hline 
\end{tabular}}
\end{subfigure}
\vspace{0.1cm} \\ 
\begin{subfigure}[t]{\textwidth}
{\large (B)} \vspace{0.1cm} \\ 
\includegraphics[width=\linewidth]{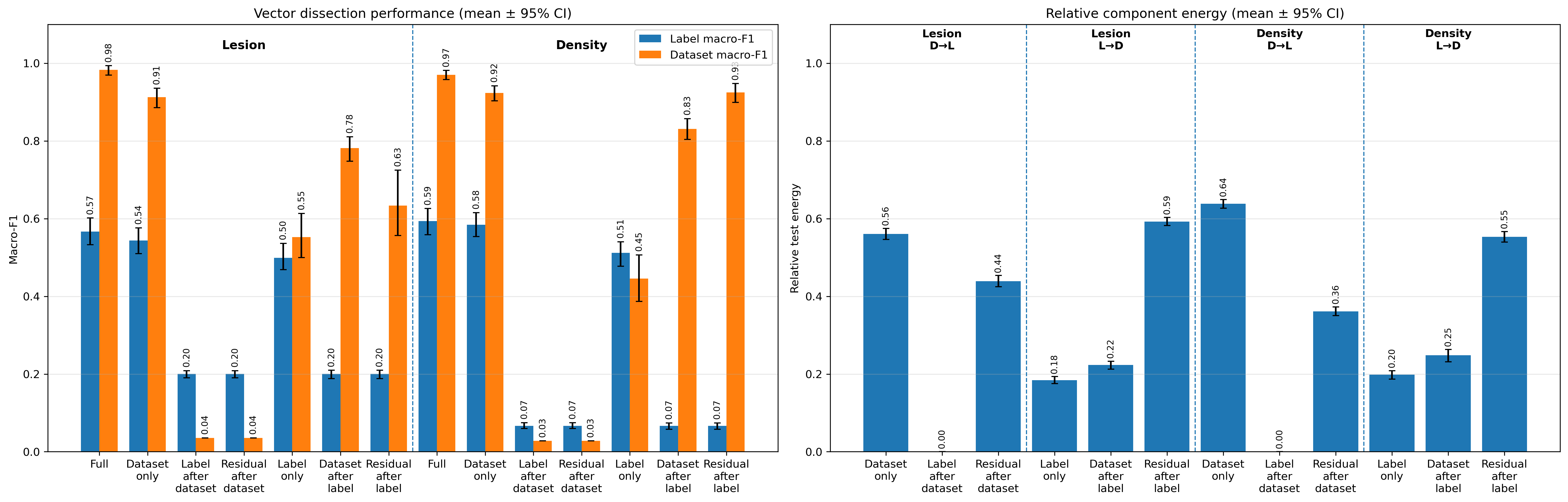}
\end{subfigure}
\caption{\textbf{Feature decomposition reveals low task-to-dataset signal ratio and strong entanglement between task and dataset features}. (A) Maximum Mean Discrepancy (MMD), Proxy MI, and Dataset Discriminability Score (DDS) computed in embedding space, reported as cross-dataset MMD and proxy MI (lower indicates reduced dataset separation) and cross-class MMD and proxy MI for lesion labels (higher indicates stronger class separability). DDS corresponds to the macro-F1 of a multinomial logistic regression probe trained to predict dataset identity from embeddings using 5-fold cross-validation (each point = one fold; lower indicates weaker identifiability). (B) Sequential vector dissection of MammoCLIP embeddings across lesion and density tasks. Left: macro-F1 scores for task and dataset prediction across decomposed components. Right: relative energy of the components.}
    \label{fig:metrics}
\end{figure}

These global metrics reveal the amount of information encoded in the embeddings about the task and the dataset. However, they do not reveal whether the task and dataset occupy separable or entangled subspaces. To investigate this, we perform a sequential decomposition of dataset- and label-aligned components in the embedding space. Figure~\ref{fig:metrics}B shows the out-of-sample sequential decomposition of MammoCLIP features into dataset-aligned, label-aligned, and residual components for both the lesion and density classification tasks. The same decomposition analysis performed on other FMs reproduces the qualitative pattern of label-dataset entanglement and residual dataset-only information, although the strength and energy distribution of these components varied across encoders (Supp. Figure S~\ref{sfig:decomp-fms}).

The sequential vector dissection revealed a consistent organization of task- and dataset-related signals across both downstream tasks. For lesion classification, the full embedding achieved a $F1_{\mathrm{macro}}$ of 0.57 (CI 95\% $[0.53-0.60]$) while dataset identity remained highly recoverable ($F1_{\mathrm{macro}}=0.98$, CI 95\% $[0.97,0.99]$). In the dataset-first dissection, the dataset-only component preserved most of the dataset information ($F1_{\mathrm{macro}}=0.91$, CI 95\% $[0.89,0.94]$) and retained nearly all lesion performance (lesion $F1_{\mathrm{macro}}=0.54$, CI 95\% $[0.51, 0.58]$, no significant difference with $F1_{\mathrm{macro}}$ with full embedding), whereas the label-after-dataset and residual components were near chance for both lesion and dataset prediction. This dataset-only subspace accounted for $\sim56\%$ of the test energy, while the label-after-dataset component contributed negligible energy. In the label-first dissection, a moderately predictive label-only component was recovered (lesion $F1_{\mathrm{macro}}=0.50$, CI 95\% $[0.47, 0.54]$, significantly different at $\alpha=0.05$ from performance achieved with the full dataset). This label-only component remained partially dataset-informative (dataset $F1_{\mathrm{macro}}=0.45$, CI 95\% $[0.39,0.51]$), while the residual dataset-after-label component remained strongly dataset-predictive ($F1_{\mathrm{macro}}=0.83$, CI 95\% $[0.80,0.86]$) and no longer supported the task. Breast density followed the same overall pattern, with similar task performance ($F1_{\mathrm{macro}}$ of 0.59 for the full embedding) and embedding decomposition. 

The two decomposition orders provide complementary, bounding views of the same underlying structure. The dataset-first decomposition yields a conservative lower bound on the clinically recoverable signal, independent of the dataset structure. This represents the worst-case scenario for any post-hoc mitigation strategy that suppresses dataset-aligned directions. The label-first decomposition yields an upper bound on the task-aligned signal before any dataset removal, representing the maximum linearly recoverable clinical signal assuming dataset information has not yet been discarded. The gap between these two bounds provides a linear-probe estimate of the potential cost of removing dataset-aligned directions before task prediction. Conversely, the persistence of a strongly dataset-predictive residual component after label-first removal confirms that a substantial portion of the embedding encodes dataset-specific variation that is weakly predictive of the clinical task under our linear probes, yet remains strongly predictive of dataset identity. Together, these two bounds characterize the feasibility space of post-hoc linear mitigation: the recoverable clinical signal is weak, and much of it is geometrically entangled with the dataset structure.

\subsection{Metadata-guided analysis of candidate shortcut mediators}
The previous analyses showed that task and dataset-related signals are strongly entangled in the embedding space. However, they do not indicate which observable factors may contribute to this entanglement. We therefore perform an exploratory metadata-guided analysis of MammoCLIP's aggregated classifier performance to identify candidate shortcut mediators. Our rationale is that clinical or demographic metadata, such as age, may correlate with the target label and vary across datasets. If such metadata systematically shifts model outputs at a fixed true label, they may contribute to dataset-dependent prediction behavior.

\begin{figure}[t]
    \centering
    {\large (A)}
    \includegraphics[width=0.45\linewidth]{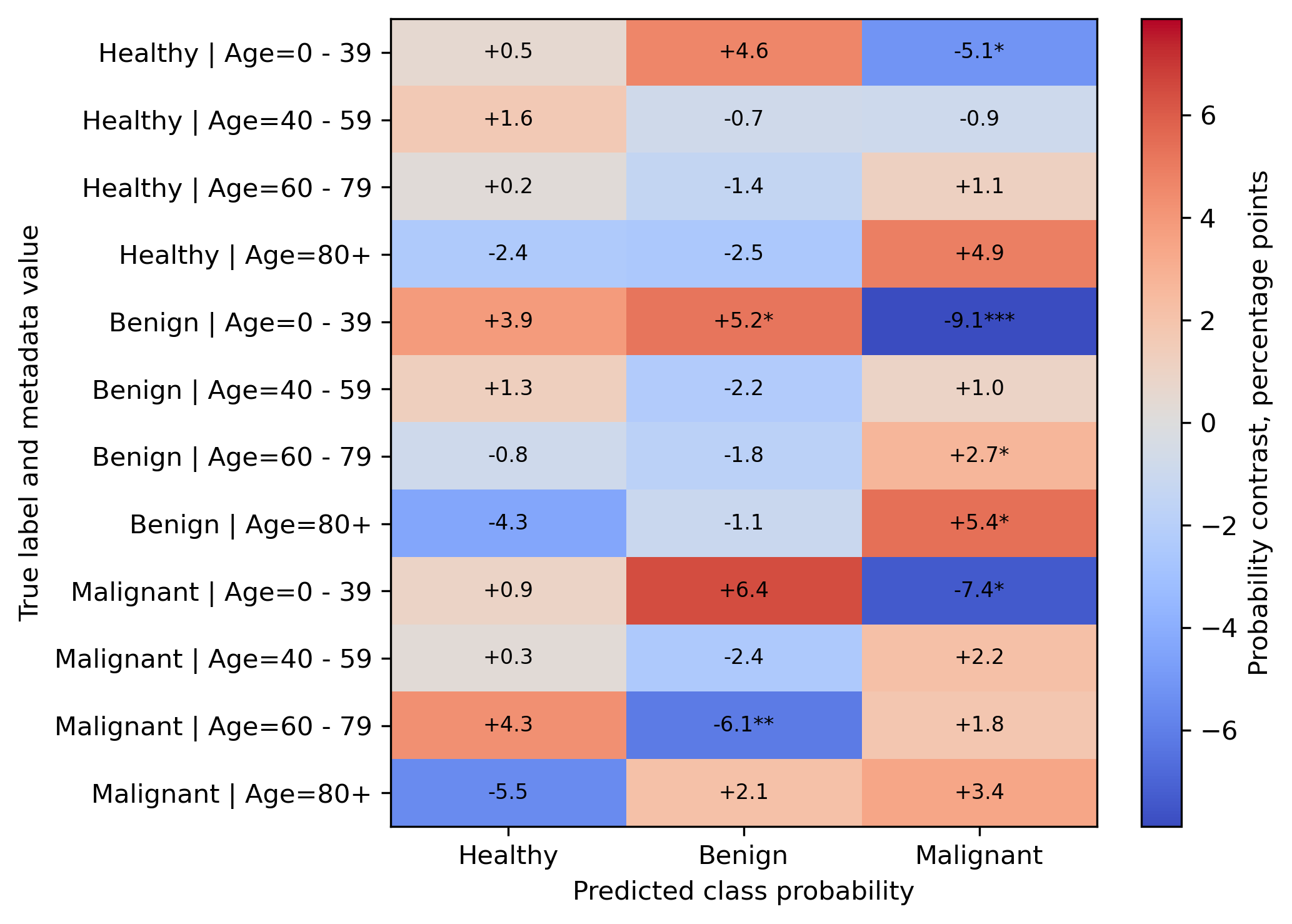} 
    {\large (B)}
    \includegraphics[width=0.45\linewidth]{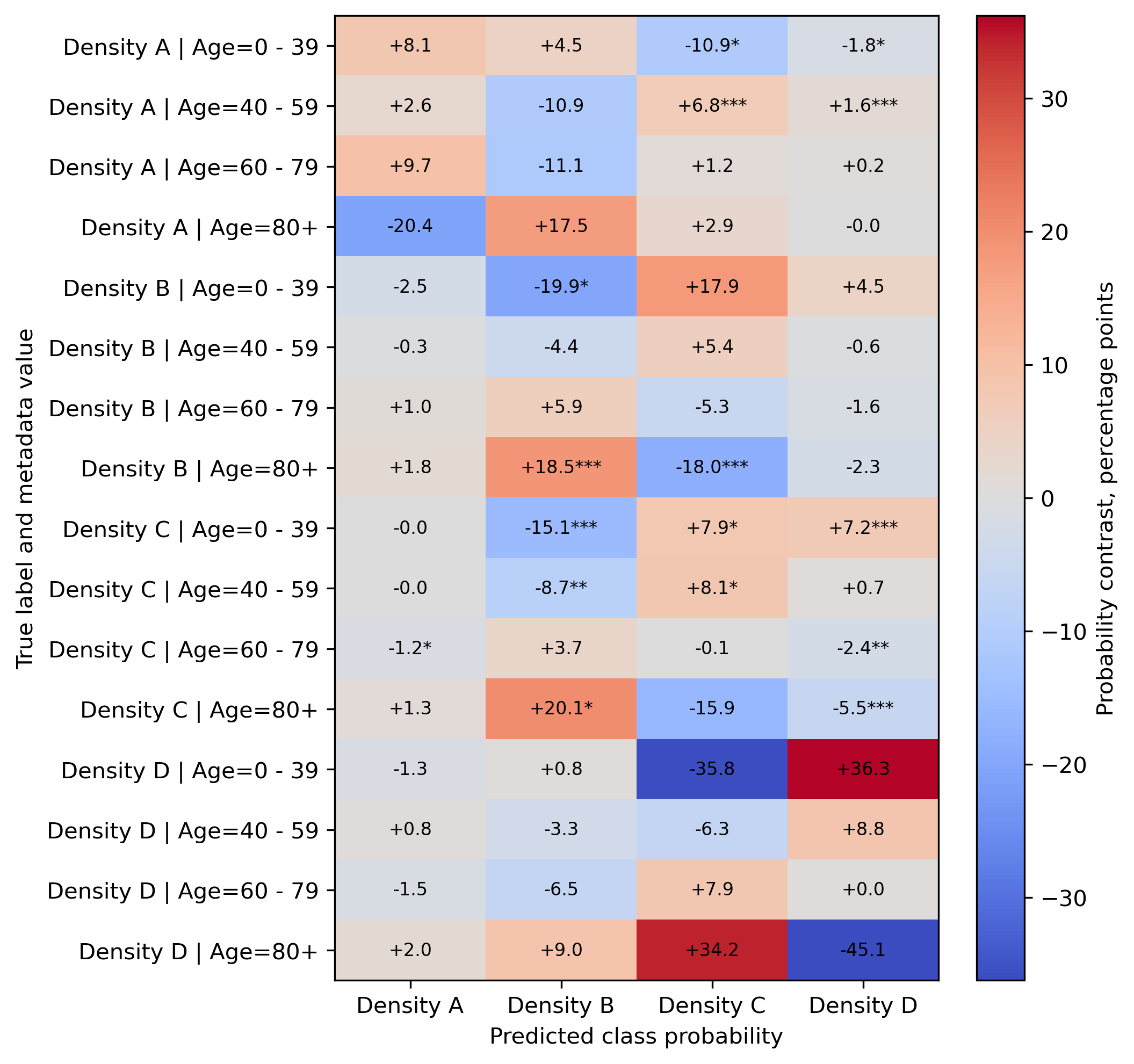} 
    \caption{\textbf{Metadata-guided exploratory analysis of candidate shortcut mediators for MammoCLIP}. Heatmaps show one-vs-rest probability contrasts for age groups, stratified by true label and adjusted for dataset identity. Each cell reports the change in predicted probability, in percentage points, for the corresponding predicted class when comparing one age group against the average of the remaining age groups. Positive values indicate that the age group increases the probability of the corresponding predicted class. Stars indicate FDR-corrected significance.}
    \label{fig:metadata_shortcut_mediators}
\end{figure}

In lesion classification, age induces systematic label-dependent shifts in predicted probabilities (Figure~\ref{fig:metadata_shortcut_mediators}A). Among true ``Healthy'' samples, the 60 - 79 and 80+ age groups exhibit an increased probability of being predicted ``Malignant'' by \(+1.1\) and \(+4.9\) percentage points, respectively, compared with the average of the remaining age groups. A similar pattern is observed among true ``Benign'' samples with increased predicted probability for the class ``Malignant'' in the 40 - 59, 60 - 79 and 80+ age groups by \(+1\), \(+2.7\) and \(+5.4\) percentage points, respectively. In these same lesion $\times$ age groups, the probability of being correctly classified as ``Benign'' dropped by \(-2.2\), \(-1.8\) and \(-1.1\) percentage points. Conversely, among true ``Malignant'' samples, samples from the 0 - 39 age group are shifted away from the correct class, with a \(-7.4\) percentage points decrease in the probability of being predicted as ``Malignant'' and a \(+6.4\) percentage points increase in the probability of being predicted as ``Benign''. This pattern is consistent with an age-associated malignancy prior: age, or imaging and cohort factors correlated with age, may partially mediate shortcut-like behavior in the lesion classifier. However, this finding should be interpreted cautiously, because age is also a clinically meaningful variable: breast cancer incidence and prevalence are known to increase with age \citep{world_health_organization_breast_2026}. Therefore, the observed age-related shifts may reflect a mixture of clinically valid risk structure, dataset-level cohort composition, and potentially non-transferable age-associated cues encoded in the images.

In density classification, age does not produce a uniform shift toward a single predicted class (Figure~\ref{fig:metadata_shortcut_mediators}B). The strongest age-dependent shifts were observed for true B- and D-density samples. Among true B-density samples, samples from the 0 - 39 age group show a marked shift toward predicted density C, with a \(+17.9\) percentage points increase for predicted C and a \(-19.9\) percentage points decrease for the correct class B. Conversely, individuals from the 60 - 79 and 80+ age groups have an increased probability of being correctly classified as density B by \(+5.9\) and \(+18.5\) percentage points, respectively, while having a decreased probability of being predicted as C by \(-5.3\) and \(-18.0\) percentage points. Among true D-density samples, those from the 0-39 age group are strongly favored for the correct class D (+36.3 percentage points). In contrast, the 80+ age group showed the opposite pattern, with a +34.2 percentage points increase in the probability of being predicted density C and a -45.1 percentage points decrease for the correct class D. These results suggest that age-associated cohort structure may influence density classification through label-specific shifts between density categories, rather than through a single global age effect. Notably, several shifts occur between adjacent density classes, such as B-C and C-D, which is consistent with age affecting the model's decision boundaries in regions where visual categories are already difficult to separate. The same metadata-guided contrast analysis is repeated for additional Foundation Models and reported in Supp. Figures S~\ref{sfig:metadata-fms-diag} and S~\ref{sfig:metadata-fms-dens}, confirming that age-associated probability shifts are not unique to MammoCLIP. 

Together, these findings suggest that the observed dataset-dependent behavior may not arise solely from acquisition or preprocessing artifacts, but also from cohort-level clinical and demographic structure. Metadata such as age can be correlated with clinical labels, dataset composition, and image appearance, making them plausible candidate mediators of shortcut-like behavior. Because the analysis is observational and metadata may be correlated with both the clinical phenotype and dataset identity, these results should be interpreted as preliminary evidence for candidate shortcut mediators rather than as causal identification of the underlying cues. 

\subsection{Evaluating mitigation trade-offs}

\begin{table}[b!]
\caption{\textbf{Bias-mitigation strategies trade aggregate performance for reduced dataset-level disparities, with substantial variation across encoders and tasks.} Weighted F1-score for unified lesion classifiers trained with different strategies on top of MammoCLIP, GLORIA, and DINOv2: linear probing on frozen features (Unified), linear-probe domain-adversarial training (LP+DANN), linear-probe worst-group optimization (LP+GroupDRO), and full and balanced fine-tuning of the backbone (FT), optionally combined with DANN or GroupDRO. Values are reported for (i) the pooled test set (``All''), (ii) the average across dataset-specific test sets (``Strat.''), (iii) the minimum and maximum performance across dataset-specific test sets (``Min-Max''). Green stars $\color{green}*$ denote a significantly lower scale of performance across datasets (Mood test with $p<0.05$) compared to the unified model, and therefore, fewer performance disparities. \textbf{Bold} font highlights methods $\times$ model combination giving the lowest performance discrepancies across datasets. \underline{Underlined} text highlights the combinations giving the best balance in overall performance versus performance discrepancies across datasets.}
\label{fig:mitigation}
\footnotesize
{\renewcommand{\arraystretch}{1.2}
\resizebox{\textwidth}{!}{
\begin{tabular}{l|ccc|ccc|ccc}
    \multicolumn{10}{c}{\textbf{Lesion classification}} \\
     & \multicolumn{3}{c|}{\textbf{MammoCLIP}} & \multicolumn{3}{c|}{\textbf{GLORIA}} & \multicolumn{3}{c}{\textbf{DINOv2}} \\
     \hline
    & All & Strat. & Scale (Min-Max) & All & Strat. & Scale (Min-Max) & All & Strat. & Scale (Min-Max) \\
    \hline
    Unified & 0.63 & 0.56 & 0.48 \tiny \it (0.40-0.88) & 0.56 & 0.49 & 0.50 \tiny \it (0.21-0.71) & 0.58 & 0.5 & 0.55 \tiny \it (0.27-0.82) \\ 
    \hline
    LP + DANN & 0.61 & 0.53 & 0.61 \tiny \it (0.22-0.83) & 0.51 & 0.48 & 0.53 \tiny \it (0.18-0.71) & 0.56 & 0.51 & 0.58 \tiny \it (0.21-0.79) \\
    \hline
    LP + GroupDRO & \underline{0.54} & \underline{0.56} & \underline{0.46} \tiny \it ({0.39-0.85}) & \textbf{{0.46}} & \textbf{{0.47}} & \textbf{0.29$\color{green}*$} \tiny \it \textbf{({0.37-0.66})} & \textbf{0.47} & \textbf{0.5} & \textbf{0.35} \tiny \it \textbf{({0.41-0.76})} \\
    \hline
    Balanced FT & \underline{0.54} & \underline{0.6} & \underline{0.44} \tiny \it (0.49-0.93) & 0.39 & 0.44 & 0.71 \tiny \it (0.16-0.87) & 0.22 & 0.26 & 0.48 \tiny \it (0.08-0.56) \\
    \hline
    Balanced FT + DANN & 0.34 & 0.34 & 0.74 \tiny \it (0.02-0.76) & 0.41 & 0.33 & 0.53 \tiny \it (0.07-0.6) & 0.32 & 0.32 & 0.73 \tiny \it (0.0-0.73) \\
    \hline
    Balanced FT + GroupDRO & 0.53 & 0.6 & 0.56 \tiny \it (0.44-0.9) & \textbf{0.48} & \textbf{0.52} & \textbf{0.33$\color{green}*$} \tiny \it \textbf{(0.39-0.82)} & 0.31 & 0.34 & 0.30 \tiny \it (0.21-0.51) \\ 
    \hline
    Full FT & \textbf{0.67} & \textbf{0.64} & \textbf{0.42} \tiny \it \textbf{(0.52-0.94)} & \underline{0.64} & \underline{0.55} & \underline{0.37} \tiny \it (0.44-0.81) & 0.32 & 0.32 & 0.73 \tiny \it (0.0-0.73) \\ 
    \hline
\end{tabular}}} 
\vspace{0.2cm}\\
{\renewcommand{\arraystretch}{1.2}
\resizebox{\textwidth}{!}{
\begin{tabular}{l|ccc|ccc|ccc}
    \multicolumn{10}{c}{\textbf{Density classification}} \\
     & \multicolumn{3}{c|}{\textbf{MammoCLIP}} & \multicolumn{3}{c|}{\textbf{GLORIA}} & \multicolumn{3}{c}{\textbf{DINOv2}} \\
     \hline
    & All & Strat. & Scale (Min-Max) & All & Strat. & Scale (Min-Max) & All & Strat. & Scale (Min-Max) \\
    \hline
    Unified & 0.72 & 0.69 & 0.31 \tiny \it (0.54-0.85) & 0.6 & 0.59 & 0.35 \tiny \it (0.43-0.78) & 0.64 & 0.61 & 0.33 \tiny \it (0.47-0.8) \\ 
    \hline
    LP + DANN & 0.71 & 0.69 & 0.30 \tiny \it (0.55-0.85) & 0.59 & 0.56 & 0.37 \tiny \it (0.39-0.76) & 0.63 & 0.61 & 0.34 \tiny \it (0.46-0.8) \\
    \hline
    LP + GroupDRO & \underline{0.7} & \underline{0.68} & \underline{0.23} \tiny \it {(0.56-0.79)} & \underline{0.56} & \underline{0.58} & \underline{0.23} \tiny \it {(0.48-0.69)} & \underline{0.57} & \underline{0.57} & \underline{0.13$\color{green}*$} \tiny \it  {(0.52-0.65)} \\
    \hline
    Balanced FT & \textbf{0.64} & \textbf{0.64} & \textbf{0.17$\color{green}*$} \tiny \it \textbf{(0.52-0.69)} & \textbf{0.63} & \textbf{0.62} & \textbf{0.19$\color{green}*$} \tiny \it \textbf{(0.54-0.73)} & 0.35 & 0.35 & 0.25 \tiny \it (0.21-0.46) \\
    \hline
    Balanced FT + DANN & 0.59 & 0.55 & 0.31 \tiny \it (0.35-0.66) & 0.6 & 0.55 & 0.44 \tiny \it (0.29-0.73) & 0.23 & 0.25 & 0.32 \tiny \it (0.08-0.4) \\
    \hline
    Balanced FT + GroupDRO & \textbf{0.66} & \textbf{0.65} & \textbf{0.18$\color{green}*$} \tiny \it \textbf{(0.54-0.72)} & \textbf{0.63} & \textbf{0.61} & \textbf{0.17$\color{green}*$} \tiny \it \textbf{(0.51-0.68)} & \textbf{0.55} & \textbf{0.53} & \textbf{0.19} \tiny \it \textbf{(0.43-0.62)} \\ 
    \hline
    Full FT & 0.73 & 0.7 & 0.28 \tiny \it (0.55-0.83) & 0.72 & 0.68 & 0.32 \tiny \it (0.54-0.86) & 0.55 & 0.48 & 0.45 \tiny \it (0.25-0.7) \\ 
    \hline
\end{tabular}}}
\end{table}

The sequential decomposition and metadata-guided contrasts suggest that dataset-dependent behavior is unlikely to arise from a single, isolated dataset direction (Figures~\ref {fig:metrics} and \ref{fig:metadata_shortcut_mediators}). Instead, clinically relevant and dataset- or cohort-associated signals appear partially entangled, with age-associated factors inducing label-specific shifts in predicted probabilities. We therefore evaluate whether standard mitigation strategies can reduce these disparities without suppressing clinically useful signals. Specifically, we apply Domain Adversarial training (DANN) and Group-wise Distributionally Robust Optimization (GroupDRO) on top of the FMs frozen backbone, which we refer to as ``LP'' for linear probe. Additionally, to increase the amount of task-related information in FMs embeddings, we fine-tune the models on the full aggregated dataset and with balanced subsampling (100 samples per class per dataset, referred to as ``FT''). FT-based variants with GroupDRO and DANN are also implemented.

First, we observe the classification performance for breast lesion classification using the different techniques. Tables~\ref{fig:mitigation} (rows 1--3) summarize weighted F1-scores for mitigation techniques applied on top of frozen embeddings. Relative to the unified classifier, these techniques do not seem to affect stratified performance. However, with GroupDRO, stratified and overall performance are closer together, thereby better highlighting potential failures. Similar behavior is observed for density classification (Table~\ref{fig:mitigation}, bottom table (rows 1--3)).

\begin{figure}[ht]
\begin{subfigure}[t]{\textwidth}
{\large (A)} \\
\resizebox{\textwidth}{!}{
\begin{tabular}{l|cc|cc|c|cc|cc}
\hline
 & \multicolumn{2}{c|}{\textbf{MMD}} & \multicolumn{2}{c|}{\textbf{Proxy MI}} & \textbf{DDS} & \multicolumn{2}{|c}{\textbf{MMD}} & \multicolumn{2}{|c}{\textbf{Proxy MI}} \\
 & Dataset $\downarrow$ & Lesion $\uparrow$ & Dataset $\downarrow$ & Lesion $\uparrow$ & $\downarrow$ & Dataset $\downarrow$ & Density $\uparrow$ & Dataset $\downarrow$ & Density $\uparrow$\\
\hline
LP + DANN & 0.05$^{**}$ & 0.02 & 0.41 & 0.08 & 0.93$^{**}$ \tiny \it (0.0028) & 0.04$^{**}$ & 0.02 & 0.38 & 0.20 \\
FT & 0.05$^{**}$ & 0.03 & {0.20}$^{**}$ & \textbf{0.10}$^{**}$ & 0.90$^{**}$ \tiny \it (0.0026) & 0.01$^{**}$ & 0.05 & \textbf{0.10}$^{**}$ & \textbf{0.37}$^{**}$ \\
FT + DANN & \textbf{0.008}$^{**}$ & 0.001 & 0.54 & 0.09$^{**}$ & 0.89$^{**}$ \it \tiny (0.0043) & \textbf{0.008$^{**}$} & 0.009 & 0.47 & 0.33$^{**}$ \\
FT + GroupDRO & 0.04$^{**}$ & \textbf{0.04} & \textbf{0.17$^{**}$} & 0.09$^{**}$ & 0.88$^{**}$ \it \tiny (0.0047) & 0.04$^{**}$ & \textbf{0.14}$^{**}$ & 0.11$^{**}$ & \textbf{0.37}$^{**}$ \\
\hline 
\end{tabular}}
\end{subfigure}
\vspace{0.2cm} \\ 
{\large (B)} \\ 
\begin{subfigure}[t]{\textwidth} 
\bf \centering Breast lesion \\
\includegraphics[width=1\textwidth]{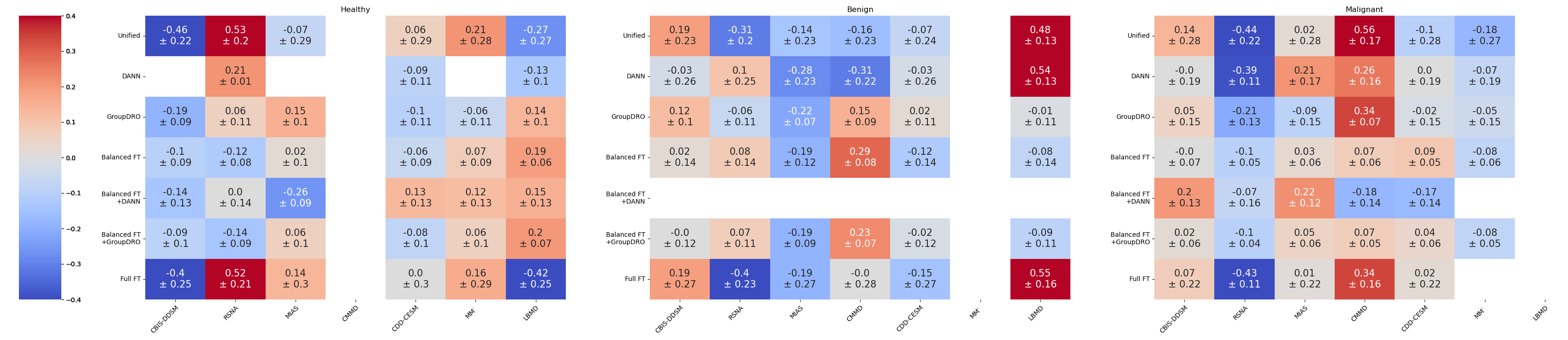} \\ 
\bf \centering Breast density \\
\includegraphics[width=\textwidth]{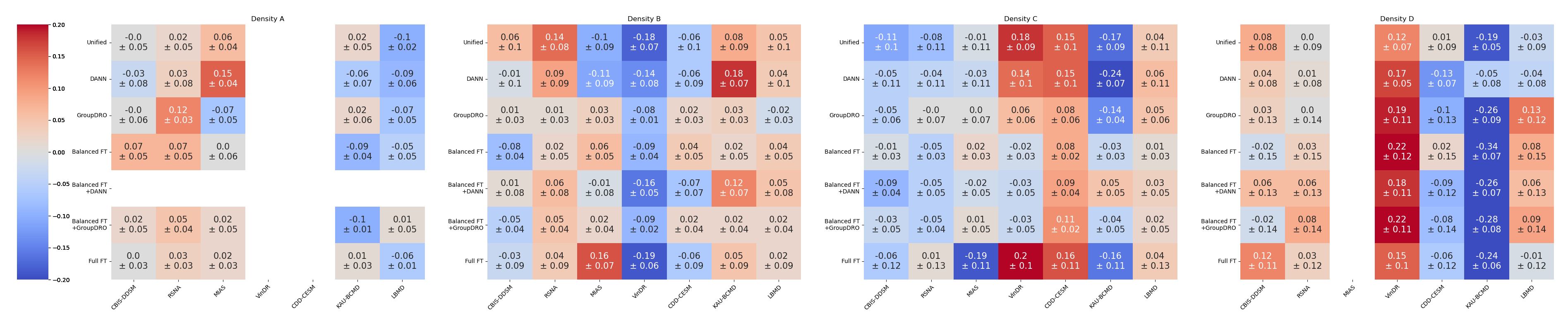}
\end{subfigure}
\caption{\textbf{Balanced fine-tuning partially reduces dataset-level disparities across datasets.} Average Odds Difference (AOD) scores across datasets for MammoCLIP on breast lesion classification (top panel) and breast density classification (bottom panel). A value close to 0 indicates fairness for the dataset-class combination. }
    \label{fig:fairness-mitigation}
\end{figure}

These residual disparities indicate that reweighting and adversarial objectives can attenuate, but not fully suppress, dataset-dependent behavior, especially when embeddings retain strong dataset signatures and show a low task-to-dataset signal ratio. Balanced fine-tuning primarily reduced the spread of dataset-specific performance, but its effect on aggregate performance is mixed and dependent on the encoder, task, and mitigation objective (Figure~\ref{fig:fairness-mitigation}B). Adding GroupDRO on top of fine-tuning improved the balance between stratified performance and performance spread in some model–task combinations (Table~\ref {fig:mitigation}, row 6), but the effect was not uniform across FMs. Fine-tuning on the entire train set, without rebalancing classes within each dataset, does not yield significantly higher performance or correct cross-dataset performance discrepancies (Figure~\ref{fig:fairness-mitigation}B). 

To assess how representation adaptation changes shortcut-risk diagnostics, we measure task-to-dataset signal ratio in the embedding space (the output of fine-tuned image encoders for FT variants or the fine-tuned fully connected layer for LP-DANN). Note that the LP-GroupDRO strategy does not modify the embedding space; thus, evaluation results remain the same as frozen MammoCLIP. DDS (Figure~\ref{fig:fairness-mitigation}A) remain elevated across strategies ($0.88$-$0.97$), indicating that dataset identity is still linearly recoverable and therefore accessible to downstream classifiers. However, we observe a significant decrease in DDS between LP-based strategies (Unified and DANN) and FT-variants, consistent with partial suppression of dataset information, although a substantial dataset signal persisted. Specifically, DDS differs significantly in the following comparisons: DANN $<$ Unified ($p<0.01$), FT $<$ DANN ($p<0.01$), FT+GroupDRO $<$ FT ($p<0.01$). Regarding the separability of samples across labels and datasets in the feature space (Figure~\ref{fig:fairness-mitigation}A), we observe a decrease in dataset MMD (from 0.19 to 0.05) in the FT and DANN variants relative to MammoCLIP, indicating lower separability of samples from the same class across datasets. Lesion MMD does not increase relative to frozen MammoCLIP, suggesting that these interventions do not substantially improve task-aligned geometry under this metric. On the contrary, the amount of information related to the dataset appears to decrease with fine-tuning (\textit{e.g.}, ProxyMI=0.33 in the unified classifier trained on frozen MammoCLIP compared to 0.20 in the fine-tuning scenario), and the amount of information related to lesion labels remains relatively stable (between 0.08 and 0.10). Overall, these results provide indications of how fine-tuning and additional mitigation strategies reduce data disparities and risks of shortcut-like behavior: (i) reducing dataset recoverability from features (low DDS and low dataset proxy MI) while (ii) decreasing sample separability across dataset labels (low dataset MMD).

\section{Discussion}\label{sec:discussion}
Building robust, generalizable AI tools for medical imaging remains challenging because multi-institutional data usually differ in several aspects. Leveraging 10 mammography datasets from multiple institutions and countries, we show that cross-dataset variability occurs at multiple levels and can severely affect dataset aggregation, consistent with our preliminary study~\citep{germani2025bias}. FMs encode clinically meaningful information (\textit{e.g.}, for breast density classification) but also retain strong dataset-specific cues. Even after careful image-level harmonization and post hoc bias mitigation, embeddings retain dataset-dependent signatures that may be exploited as correlates of the target label~\citep{compton_when_2023}. This translates to satisfying pooled performance scores that mask disparities across datasets and dataset-dependent failure modes, suggesting shortcut-like behavior in which predictions may be supported by local label priors or acquisition-specific patterns. While this phenomenon was initially observed in~\citep{germani2025bias} in balanced aggregated subsamples, it becomes even more evident under class and dataset imbalance. 

Under dataset shifts, strong pooled performance does not guarantee robust or generalizable behavior. Our embedding-level diagnostics identify several risk factors for shortcut-like behavior: i) dataset identity is strongly encoded in the features, ii) clinical labels are comparatively less separable, and iii) dataset membership remains highly recoverable from the embedding space. The sequential vector dissection of MammoCLIP's embeddings refines this interpretation by suggesting that dataset-related information is not organized as a single removable nuisance direction. Instead, the embeddings appear to contain at least two types of dataset-associated signal. First, a dataset-task-entangled component captures clinically predictive information structured along dataset-aligned directions. In the label-first decomposition, this component remains predictive of the clinical task while also retaining dataset information, indicating that part of the task signal is not completely separable from the dataset structure. Second, a residual dataset-only component remains strongly predictive of dataset identity after removing task-associated directions, while carrying limited clinical signal. This suggests that FMs encode additional dataset fingerprints that are less directly tied to the target labels. Additional decompositions across CLIP, DINOv2, GLORIA, and PubMedCLIP confirmed that the observed organization is not unique to MammoCLIP. However, the magnitude and energy distribution of dataset-associated components varied across encoders, suggesting that the pretraining strategy influences how the dataset and clinical signals are geometrically organized.

This decomposition provides a useful framework for interpreting potential shortcut sources. The dataset-task-entangled component may reflect cohort-level clinical or demographic structure that is genuinely correlated with the task, but unevenly distributed across datasets. In medical imaging, population-level biological differences, such as age-related changes, can be associated with both disease prevalence and breast tissue appearance~\citep{checka_relationship_2012,heller_breast_2015}. Our metadata-guided analysis supports this hypothesis by showing systematic, label-dependent probability shifts associated with age. In lesion classification, older age groups increased the probability of being classified as ``Malignant'' among true ``Healthy'' and ``Benign'' samples, whereas young ``Malignant'' samples were shifted toward ``Healthy'' predictions. In density classification, age primarily altered confusions between adjacent density categories. These observations of age-dependent shifts were consistent across FMs, especially for density classification, although lesion-related shifts were more encoder-dependent. These findings are consistent with the possibility that age-associated cohort structure partially mediates shortcut-like behavior through the dataset-task entangled component.

By contrast, the residual dataset-only component is more likely to include cues that identify the dataset but are not directly clinically meaningful. Although our decomposition does not identify the visual content of this residual component, plausible sources include pixel-intensity distributions, acquisition protocols, scanner characteristics, bit depth, preprocessing pipelines, image resolution, markers, and other dataset-specific visual fingerprints. These factors may be easier for FMs to encode than subtle clinical cues, even after image harmonization, and may remain accessible to downstream classifiers as dataset identifiers. Importantly, both interpretations remain observational: age-related shifts do not prove that the model directly uses age, and dataset-only residuals do not identify a specific acquisition artifact. Rather, the decomposition and metadata-guided contrasts suggest complementary candidate mechanisms: cohort-level variables may explain part of the dataset-task entanglement, whereas acquisition and preprocessing cues may explain residual dataset-only information. Disentangling these sources will require study designs that jointly report clinical and acquisition metadata and evaluate models in matched, balanced, or counterfactual settings.

Standard post hoc mitigation strategies and fine-tuning do not eliminate dataset-dependent behavior, suggesting that once spurious information is encoded at the feature level, a downstream head has limited capacity to disentangle it from the clinical signal, especially when the clinical-only signal is limited and entangled with confounding factors. Fine-tuning with a small, balanced set of samples per dataset–class combination yielded more consistent dataset-level behavior, although aggregate task performance did not uniformly improve and sometimes decreased. This targeted adaptation increased overall and per-dataset performance, reduced dataset recoverability in the learned features, improved class separability in the feature space, and mitigated dataset-dependent prediction biases. In several settings, these changes were also accompanied by improved calibration consistency across datasets (Supp. Figure S~\ref{sfig:calib-mitig}), suggesting potential reliability benefits that warrant further validation.

This study has limitations. First, our evidence for risk factors of shortcut-like behavior is largely observational (\textit{e.g.}, linear retrieval of dataset identity from FM embeddings), so the results should be interpreted as consistent with reliance on dataset-associated cues rather than a causal identification of these cues. Second, unified evaluation requires harmonizing heterogeneous label taxonomies and operating with uneven label availability and class prevalence across datasets; residual differences in annotation standards and cohort composition may therefore contribute to apparent dataset effects. Third, our experiments underestimate the best achievable task performance: we emphasize linear probing to isolate biases already present in frozen feature spaces; conversely, our fine-tuning experiments are intentionally lightweight. The reported gains should be viewed as proof of concept and may change with more extensive tuning or alternative adaptation protocols. Fourth, the metadata-guided analysis is observational and limited by metadata availability, missingness, and collinearity between metadata and dataset identity. In particular, age may reflect clinically meaningful biological variation, cohort composition, screening practices, or unmeasured acquisition factors. Therefore, age-related probability shifts should not be interpreted as causal evidence that the model directly uses age. Rather, they prioritize candidate mediators that should be tested through age-balanced evaluation, matched subsampling, or image-level counterfactual interventions. Extending these analyses will be essential to establish generality. 

Overall, our results show that, in the context of FMs under dataset shift, strong aggregate performance can mask dataset-dependent behavior. A substantial fraction of the information encoded in FM representations supports the recovery of dataset identity, while clinically relevant signals remain strongly entangled with dataset-specific structure. These findings highlight the challenges of aggregating multi-institutional datasets under real-world heterogeneity, where clinical labels may correlate with confounding acquisition or demographic factors that vary across datasets. Effective deployment of FMs in such settings will require stronger representation-learning objectives, together with evaluation protocols that report pooled and dataset-stratified performance, include label-prior controls, assess per-dataset calibration, and quantify representation-level dataset recoverability. These requirements align with recently established international consensus guidelines for trustworthy and deployable AI in healthcare~\cite{lekadir2025future}, which explicitly call for robustness evaluation in diverse subgroups and transparent reporting of performance disparities, criteria that standard pooled-metric evaluation does not satisfy, as demonstrated in this paper.

\begin{tcolorbox}
\centering \textbf{\large Recommendations for working with Foundation Models in multi-institutional settings}
\begin{itemize}
    \item \emph{(i)~Mandatory stratified evaluation:} pooled metrics should always be complemented with dataset-stratified F1-scores, per-dataset calibration curves, and a label-prior control (\textit{e.g.}, the permuted-label baseline introduced here) to detect shortcut risk before deployment.
    \item \emph{(ii)~Representation auditing:} computing the Dataset Discriminability Score (DDS) and cross-class MMD on frozen embeddings is a lightweight, model-agnostic diagnostic that can flag high shortcut risk before any classifier is trained. A DDS close to 1.0 should be treated as a red flag requiring mitigation before downstream use.
    \item \emph{(iii)~Balanced fine-tuning as a first-line mitigation:} our experiments show that even a small, balanced adaptation set (100 samples per class per dataset) can meaningfully reduce dataset recoverability and prediction disparities, at modest computational cost.
\end{itemize}

\centering \textbf{\large Open Challenges}
\begin{itemize}
    \item \emph{(a)~Causal identification:} the metadata-guided analysis identifies age as a candidate mediator but cannot establish causality; age-balanced or counterfactual evaluation designs are needed to isolate acquisition artifacts from genuine biological variation. 
    \item \emph{(b)~Pretraining objectives:} current FM pretraining does not penalize the encoding of dataset-specific fingerprints; future work should explore dataset-invariance constraints or federated pretraining~\cite{rieke2020future} as routes to representations with a higher task-to-dataset signal ratio.
    \item \emph{(c)~Evaluation standardization:} the community lacks agreed-upon benchmarks for shortcut risk in FM embeddings; the evaluation protocol introduced here, such as DDS, MMD, proxy MI, and sequential decomposition, is a step toward such standardization, but needs validation across modalities and tasks.
\end{itemize}
\end{tcolorbox}

\subsection*{Implementation details and reproducibility}
\subsubsection*{Code availability}
All experiments are implemented in Python version 3.11 using PyTorch version 2.4.1. All public datasets are accessed under their respective licenses. Preprocessing scripts, training code, and evaluation utilities are available at \url{https://github.com/albarqounilab/fairness-mammo}. 

\subsubsection*{Data availability}
Raw mammography images are publicly available for 9 of 10 datasets. If possible, data papers presenting the datasets are cited at the first mention of each dataset. Otherwise, the permanent download link is used. A table with download links is provided in the Supplementary Materials.
Metadata files, extracted features, and pretrained models are available on Zenodo~\citep{germani_2026_19861953}, \href{https://doi.org/10.5281/zenodo.19861953}{doi:10.5281/zenodo.19861953}. 

\subsubsection*{Acknowledgments}
SA would like to acknowledge partial support from the German Academic Exchange Service (DAAD), funded by the Federal Foreign Office (AA). It was also developed within the interdisciplinary framework of the Arab-German Young Academy of Sciences and Humanities (AGYA), which is funded by the German Federal Ministry of Education and Research (BMBF) under grant 01DL20003. The authors thank their colleagues at the Lebanese Hospital Geitaoui, Beirut, Lebanon for their support. 

\subsubsection*{Competing interests}
The authors declare that they have no competing interests.

\subsubsection*{Declaration of generative AI and AI-assisted technologies in the manuscript preparation process}
During the preparation of this work, the authors used ChatGPT Thinking (v5.5) and Grammarly to improve the fluency and phrasing of draft paragraphs or sentences. After using this tool/service, the authors reviewed and edited the content as needed and take full responsibility for the content of the published article.

\printcredits

\bibliographystyle{cas-model2-names}

\bibliography{cas-refs}



\end{document}